\documentclass[10pt,twocolumn,letterpaper]{article}

\usepackage[pagenumbers]{wacv} 

\newcommand{\method}{CPV\xspace}                 
\newcommand{\std}[1]{{\scriptsize$\pm$#1}}
\newcommand{\suppref}[1]{the supplementary material}
\newif\ifarxiv \arxivfalse 
\usepackage{multirow}
\usepackage{iftex}
\ifXeTeX
  \usepackage{fontspec}
\fi
\usepackage{microtype}
\arxivtrue
\makeatletter
\DeclareRobustCommand{\suppref}[1]{\@suppref#1\@nil}
\def\@supprefsec{sec:}
\def\@suppref#1#2#3#4#5\@nil{\def\@supprefkey{#1#2#3#4}\ifx\@supprefkey\@supprefsec\cref{#1#2#3#4#5}\else appendix \cref{#1#2#3#4#5}\fi}
\makeatother

\definecolor{wacvblue}{rgb}{0.21,0.49,0.74}
\usepackage[breaklinks,colorlinks,allcolors=wacvblue]{hyperref}

\def\wacvPaperID{*****} 
\def\confName{WACV}
\def\confYear{2027}

\title{Cross-Patient Concept Views for Surgical Vision Encoders}

\author{Jiajun Cheng \quad Shan Lin\\
Arizona State University\\
{\tt\small \{ccheng58, shan.lin.2\}@asu.edu}
}

\begin{document}
\twocolumn[{%
\renewcommand\twocolumn[1][]{#1}%
\maketitle
\vspace{-1.2em}
\begin{center}
  \captionsetup{type=figure}
  \includegraphics[width=\textwidth]{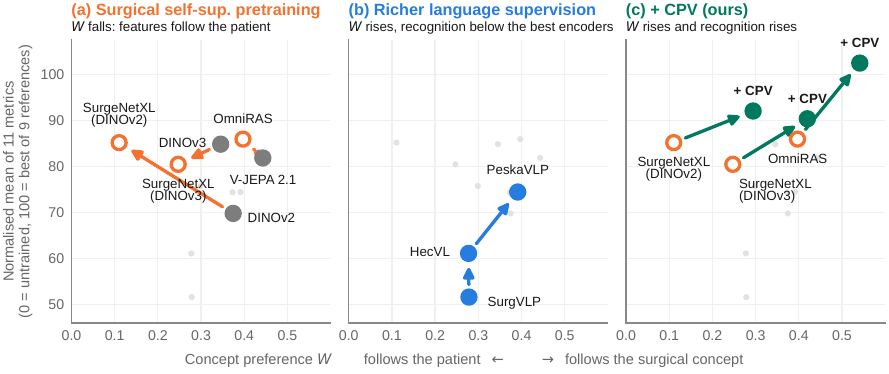}
  \vspace{-1.6em}
  \caption{\textbf{(a) Surgical self-supervised pretraining lowers $W$ below the general encoder of the same family; (b) richer language supervision raises $W\mkern-2.5mu$, but recognition stays below the strongest encoders; (c) \method raises both, from the SurgeNetXL encoders and OmniRAS.}
  $x$: concept preference $W$ on SAR-RARP50 and GynSurg, the two benchmarks that no encoder saw in pretraining.
  $y$: recognition with all labels, the normalised mean of the 11 official linear-probe metrics (0: untrained ViT-L; 100: best of nine reference encoders).
  Dashed: same family, larger model; hollow: saw videos of other test sets in pretraining; grey: other existing encoders.}
  \label{fig:teaser}
\end{center}
\vspace{0.5em}
}]
\begin{abstract}
Surgical vision encoders are pretrained with self-\hspace{0pt}supervision or with the narration of surgical lectures, and they are judged on benchmarks with labels from many patients.
There, it is enough that the features contain the needed information; with labels from a few patients, the information also has to be easy to read out.
We analyse which information dominates the features of 11 encoders with the concept preference $W\mkern-2.5mu$: whether a clip lies nearer to the same surgical concept in another patient or to a different concept in the same patient.
On four benchmarks, the patient wins in 39 of the 44 encoder--benchmark pairs, and the standard probe does not show it.
We propose cross-patient concept views (\method), which fine-tune a pretrained encoder with a JEPA objective on pairs of clips that share a concept, selected by the narration of surgical videos, but come from different videos and uploaders; the encoder never sees text.
From each of the three surgical self-supervised encoders among the 11, \method raises $W$ on all four benchmarks and improves 8, 11 and 10 of the 11 official metrics; with labels from only one to eight patients, it is above its starting encoder in 67 of 72 cases (three encoders $\times$ six metrics $\times$ four label budgets).
Aligning the same clips with their captions helps in fewer cases (56) and loses part of what the captions leave out: on the two metrics whose labels the narration almost never names, \method is above alignment in 10, 9 and 10 of the 10 comparisons per encoder (two metrics $\times$ five label budgets).
\end{abstract}

\section{Introduction}
\label{sec:intro}

Foundation models have changed medical image analysis: one encoder, pretrained on large unlabelled collections, transfers to many tasks and generalises across sites and populations~\cite{moor2023gmai,retfound}.
Surgery follows the same path~\cite{schmidgall2024}.
Surgical vision encoders are pretrained on large collections of recorded procedures~\cite{surgenet,endofm,endovit,gsvit,surgvista,omniras} and reused, with a light head, for phase recognition, action triplets and other downstream tasks whose labels are expensive to obtain~\cite{maierhein2022sds}.

These encoders are normally trained in two ways.
Self-supervision and self-distillation~\cite{dinov2,dinov3,vjepa2} learn from the video alone, need no annotation and scale with the data; most surgical encoders are built this way~\cite{surgenet,endofm,endovit,surgvista}.
Language supervision~\cite{clip} aligns each clip with the narration of surgical lectures~\cite{surgvlp,hecvl,peskavlp}; the text names instruments, actions and anatomy, so the features are organised by surgical concepts and can be used without task labels.

However, both ways of training an encoder have their own limitations.
Surgical narration is spoken commentary, transcribed automatically and only loosely tied to what is on screen~\cite{surgvlp,hecvl,peskavlp}; a caption only approximates what an image contains~\cite{dinov2,santurkar2022caption}; and aligning one global vector per clip with one per sentence leaves visual detail unresolved~\cite{tong2024eyes,yuksekgonul2023bow,cheng2026trajpred,cheng2026latent}.
Self-supervision and distillation, on the other hand, capture spatial and motion detail, and their dense features are spatially coherent~\cite{dinov2,dinov3,vjepa2}.
But they have a preference of their own: an encoder keeps what its training views share~\cite{infomin,kugelgen}, and that a feature contains enough information does not mean that a predictor can read it out easily~\cite{xu2020usable,whitney2020complexity,dubois2020dib}.

Most existing work evaluates surgical vision encoders primarily through downstream task performance.
Common benchmarks for phase, step, action, and action triplet recognition~\cite{cholect50,multibypass,sarrarp50,gynsurg} provide annotated training data from a diverse set of patients.
Given sufficient patient diversity, a downstream probe may learn to extract task-relevant information even when it is entangled with patient-specific visual variation.
Under this protocol, encoders that retain rich visual information can perform well even without surgical pretraining.
Indeed, in our evaluation, a general-domain encoder, DINOv3~\cite{dinov3}, scores as high as the three surgical self-supervised encoders we test on the mean of the 11 official metrics (52.0 vs.\ 51.4 to 53.2).

In practice, however, such diversity is not always available.
Legal and ethical restrictions on surgical video sharing, together with the cost of expert annotation, can limit labeled data for a downstream task to a handful of patients or even a single procedure video~\cite{maierhein2022sds,yu2019tiny,ramesh2023dissecting,acrossor,spa}.
In these settings, a downstream probe has limited opportunity to learn which visual cues generalize across patients.
This raises a question beyond whether an encoder retains sufficient task-relevant information:
\textit{How readily can that information be extracted with limited patient diversity in downstream training?}
We refer to this property as \textbf{information accessibility}.

In this paper, we first analyse which information dominates the features of surgical encoders (\cref{sec:diag}).
For a clip that shows a surgical concept, the concept preference $W$ is how often the encoder places it closer to the same concept in another patient than to a different concept in the same patient.
A low $W$ does not mean that an encoder is poor or that the concept is missing from its features; it means that the patient dominates them, which is a matter of accessibility.
The patient dominates: it wins in 39 of 44 encoder--benchmark pairs (11 encoders, four benchmarks), on the two benchmarks that no encoder saw in pretraining surgical self-supervised encoders have a lower $W$ than the general encoders of the same family (\cref{fig:teaser}a), and the standard many-patient probe does not show it.
A likely reason is the data: the pretraining frames come from recorded procedures, and one procedure is one patient, one camera and one team, so views of the same video always share the anatomy and the overall colour tone of the endoscope.

Inspired by JEPA~\cite{lejepa,vjepa2} and by the observation that the choice of views decides what an encoder keeps~\cite{infomin,kugelgen}, we propose cross-patient concept views (\method, \cref{fig:pipeline}) to fine-tune a pretrained encoder with good views for surgery (\cref{sec:method}).
A language model turns the narration of surgical videos on YouTube~\cite{surgatlas} into concept slots (instrument, action, target anatomy, event), and \method pairs two clips that share a slot but come from a different video and a different uploader.
The two clips are matched as images with a JEPA objective and SIGReg~\cite{lejepa}, without negatives; the narration selects the pair and is never the target.

Added to three of the 11 encoders, the surgical self-supervised ones, \method raises $W$ on all four benchmarks from every one of them and improves 8, 11 and 10 of the 11 official metrics (\cref{sec:plugin}); with labels from one to eight patients it is above its starting encoder in 67 of 72 comparisons (three encoders $\times$ six metrics $\times$ four numbers of patients; \cref{sec:fewlabel}).
Aligning the same clips with their captions, from the same encoders, gives a lower $W$ and a lower mean score from every start, and loses more of what the captions leave out: on the official metrics whose labels the narration almost never names, \method is above alignment in 10, 9 and 10 of the 10 comparisons per encoder (two metrics $\times$ five numbers of labelled patients; \cref{sec:align,sec:unsaid}).

Our contributions are:
\begin{itemize}

\item We introduce concept preference $W$ and show across
11 encoders and four surgical benchmarks that strong
downstream performance can coexist with a pronounced
same-video preference.

\item We propose cross-patient concept views (\method),
which use surgical narration to select concept-matched
visual pairs across videos and uploaders, without
direct text alignment or negative pairs.

\item Across three surgical encoders, we find that
changes in $W$ correlate more strongly with recognition
gains under limited supervision, and that \method
outperforms video--text alignment on tasks whose
labels are rarely mentioned in narration.

\end{itemize}
\section{Related Work}
\label{sec:related}

\paragraph{Surgical vision encoders.}
Self-supervised models scale data and architecture, after Ramesh \etal~\cite{ramesh2023dissecting} showed that natural-image recipes do not transfer to surgery as is: SurgeNetXL~\cite{surgenet}, EndoViT~\cite{endovit} and Endo-FM~\cite{endofm} pretrain on endoscopic images or clips, and SurgVISTA~\cite{surgvista} on surgical video.
Their training signal comes from within individual videos.
Recent work has also systematically evaluated the label
efficiency of surgical encoders with as few as one labelled
training video~\cite{stilz2026surge}.
We further investigate how the organisation of pretrained
features relates to recognition performance under limited
patient diversity.

\paragraph{Choosing positives and negatives.}
Which views count as positives decides what a self-supervised model learns~\cite{infomin,kugelgen}.
Positives can come from nearest neighbours~\cite{nnclr}, from labels~\cite{supcon} or, in natural images, from language similarity~\cite{lgs}, which we include as a control (caption-neighbour pairs, \cref{tab:main}).
In medical imaging, MedAug~\cite{medaug} and SCALP~\cite{scalp} pair two images of the same patient; in surgical video we find the opposite, as same-video positives lower $W\mkern-2.5mu$.
Contrastive learning treats every sample that is not paired with the anchor as a negative.
A sample is often unpaired only because of how the pairs were formed, not because it shows something different, and it is then pushed away wrongly~\cite{arora2019,debiased,fnc}.
Such false negatives are common in medical and surgical data: images and reports of different patients carry the same findings~\cite{medclip}, slices at the same position in different volumes show the same anatomy~\cite{poscl}, and clips of surgical videos overlap in content although they are not paired~\cite{hypervlp,surgnarrator}; these works re-weight or remove them.
In our data, the narration names only part of what a clip shows (\cref{sec:method}), so two clips without a shared concept can still show the same instrument or anatomy.
Non-contrastive objectives avoid negatives altogether~\cite{byol,vicreg,lejepa}; \method uses the JEPA objective with SIGReg~\cite{lejepa}; joint-embedding prediction has also been used for surgical video~\cite{cheng2026pra}.

\paragraph{Patient identity and usable information.}

Medical image classifiers exploit the hospital, the scanner or the patient when these correlate with the label~\cite{zech2018,degrave2021,shortcut,dfr}, and foundation-model features re-identify patients~\cite{nebbia2025} or rely on contextual cues rather than on clinically relevant visual evidence~\cite{cheng2026surgxbench,cheng2026trajpred}.
That a feature contains a signal does not make it usable: information is usable only relative to the predictor that reads it and to the data this predictor is given~\cite{xu2020usable,dubois2020dib,tschannen2020mi,achille2018invariance}, and a representation can be judged by how many labelled examples a predictor needs on top of it~\cite{whitney2020complexity,voita2020mdl}.
In surgical video retrieval, SurgCBVR~\cite{eslami2026surgcbvr}
excludes clips from the query case to prevent patient
identity from influencing retrieval.
Our diagnostic deliberately includes such clips to measure
whether a shared surgical concept outweighs the similarity
associated with a shared recording.
\section{Do Surgical Encoders Prefer the Patient?}
\label{sec:diag}

\paragraph{Concept preference $W\mkern-2.5mu$.}
A frozen encoder $f$ maps a clip (8 frames at 2\,fps) to a vector; image encoders average their global vector over the frames and video encoders average all output tokens.
For a concept $c$ of a labelled test set, we draw an anchor clip $x$ that shows $c$, a clip $A$ from the same video that does not show $c$ and lies at least 60\,s away from $x$, and a clip $B$ from another video that shows $c$.
The encoder prefers the concept if $\cos(f(x), f(B)) > \cos(f(x), f(A))$, and
\begin{equation}
  W_c = \Pr\left[\cos(f(x), f(B)) > \cos(f(x), f(A))\right]
\end{equation}
is estimated from up to 300 anchors with five $(A,B)$ draws each.
$W_c = 0.5$ means no preference; $W_c < 0.5$ means that a different concept in the same patient is closer than the same concept in another patient.
We report the median of $W_c$ over the concepts of a dataset: instruments, verbs and targets of CholecT50~\cite{cholect50} (27 concepts; its 45 CholecT45 videos), instrument presence and actions of SAR-RARP50~\cite{sarrarp50} (13), steps and bleeding of MultiBypass140~\cite{multibypass} (43), and actions, bleeding and smoke of GynSurg~\cite{gynsurg} (7).
No encoder is trained on the labels of these test sets, but some saw their videos in pretraining (\cref{sec:exp}).

\textbf{Some surgical encoders prefer it more than general-domain pretrained encoders.}
We test 11 encoders: general (DINOv2, DINOv3, V-JEPA~2, V-JEPA~2.1~\cite{vjepa21}), surgical self-supervised (SurgeNetXL with DINOv2 and DINOv3, OmniRAS~\cite{omniras}) and surgical vision--language (SurgVLP, HecVL, PeskaVLP, RASO~\cite{raso}), plus an untrained ViT-L.
In 39 of the 44 encoder--benchmark pairs (11 encoders $\times$ four benchmarks), the median $W$ is below 0.5: most concepts are closer to a different concept of the same patient than to themselves in another patient.
The threshold of 0.5 alone overstates what pretraining learned: the untrained ViT-L is below 0.5 on all four datasets, as clips of one video share low-level appearance, and we therefore compare with it.
Averaged over the four datasets, the untrained ViT-L reaches $W = 0.29$; SurgeNetXL-DINOv2 (0.10) is below it, \ie after its surgical pretraining it prefers the patient more than random features do, and the other ten encoders are above it.
Nearest neighbours show the same preference: for CholecT50 clips that show a bipolar, hook, scissors, clipper or irrigator, the five nearest other clips (excluding the same video within 60\,s) come from the same patient in 99\% (SurgeNetXL-DINOv2) and 70\% (SurgeNetXL-DINOv3) of the cases, whereas a random clip comes from the same patient with probability 2.3\%.
Under the standard protocol, with labels from many patients, the same SurgeNetXL-DINOv2 is among the strongest encoders (\cref{fig:teaser}a), so the official benchmarks do not reveal its preference for the patient.
A low $W$ therefore does not make an encoder weak; it concerns accessibility: when the patient dominates the features, a probe may need labels from many patients to separate the concept from it (\cref{sec:fewlabel}).
\section{Cross-Patient Concept Views}
\label{sec:method}

\begin{figure*}[t]
  \centering
  \includegraphics[width=\textwidth]{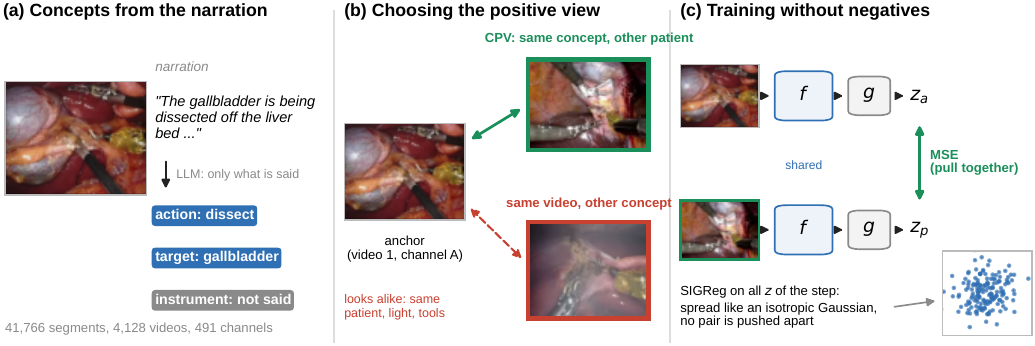}
  \caption{\textbf{Cross-patient concept views: the narration chooses the pair, and the two clips are matched as images.}
  (a) A language model fills concept slots from the narration of each segment, only with what is said.
  (b) The positive view is a clip with the same concept from another video and another YouTube channel (green), never from the anchor's own video (red), which shares the patient even when the concept differs.
  (c) A shared encoder $f$ and projector $g$ embed both clips; MSE pulls the pair together and SIGReg keeps the embeddings spread, so no pair of clips is pushed apart.}
  \label{fig:pipeline}
\end{figure*}

\method continues the training of an existing encoder on pairs of clips that share a surgical concept but not the patient.
It needs narrated surgical video, a rule for drawing pairs, and an objective without negatives (\cref{fig:pipeline}).

\paragraph{Concepts from narration.}
SurgAtlas~\cite{surgatlas} provides narration, timestamps and YouTube identifiers for open and minimally invasive surgical videos.
We use 41{,}766 narration segments (median length 10\,s) from 4{,}128 videos of 491 YouTube channels, with frames at 2\,fps.
For each segment, a language model (Qwen3.8-27B~\cite{qwen3}, temperature 0) fills four concept slots from the narration: instrument, action (verb), target anatomy and event.
The model fills a slot only when the narration states it and never infers it from context, so a segment carries 2.0 concepts on average and 71\% of the segments carry no instrument.
Slot values are mapped to canonical vocabularies, and we keep the 87 concepts that occur in at least two channels (24 instruments, 15 actions, 44 targets, 4 events).
The text is used only to select pairs; the encoder never sees it.

\paragraph{Pairs.}
A training pair is drawn in three steps.
(i) A slot type $s$ is drawn with probability proportional to $\sqrt{n_s}$, where $n_s$ is the number of segments that carry a concept of type $s$, so that frequent types do not dominate.
(ii) A concept $k$ of type $s$ is drawn with probability proportional to $\sqrt{n_k}$.
(iii) An anchor segment $a$ is drawn uniformly among the segments that carry $k$, and the positive $p$ uniformly among the segments that carry $k$ and come from a \emph{different video and a different channel}.
The channel rule matters because one channel often belongs to one surgeon or hospital, with the same equipment and sometimes the same patient across videos.
From each segment we take an 8-frame clip at 2\,fps (3.5\,s) at a random start inside the segment, with a random resized crop (area at least 40\%) and horizontal flip.
Two clips of a pair therefore share the concept $k$ and, by construction, neither the video nor the uploader.

\paragraph{Objective.}
The encoder $f$ maps a clip to the mean of its output tokens (video encoders) or the mean of its per-frame global vectors (image encoders), and a projector $g$ (two-layer MLP, 2048 hidden units, LayerNorm, GELU, 128 outputs) gives $z = g(f(\cdot))$.
For a step with pairs $\{(a_i, p_i)\}_{i=1}^{B}$, the loss is
\begin{equation}
  \mathcal{L} = (1-\lambda)\,\frac{1}{B}\sum_{i=1}^{B} \lVert z_{a_i} - z_{p_i} \rVert_2^2 / d \;+\; \lambda\,\mathrm{SIGReg}(Z), \quad \lambda = 0.1,
\end{equation}
where $d = 128$ and $Z$ holds the embeddings of all clips of the step on all GPUs.
SIGReg~\cite{lejepa} projects $Z$ onto 256 random directions and penalises, with the Epps--Pulley statistic, the distance of each one-dimensional distribution from a standard Gaussian.
It prevents collapse by shaping the distribution of all embeddings; it does not push any particular pair of clips apart, so clips that share anatomy or an unlabelled instrument are not treated as different.
There is no predictor, no momentum encoder and no negative pair.

\paragraph{Training.}
\method starts from a pretrained encoder and trains all of its weights for 10 epochs of 40{,}000 pairs (16 pairs per GPU, 4 GPUs) with AdamW (weight decay 0.05; projector learning rate $2\times10^{-4}$), one epoch of linear warm-up, cosine decay, gradient clipping at 1 and bfloat16.
The encoder learning rate is the same for every version of an encoder that we compare.
Each encoder keeps the input size of its frozen evaluation: 336\,px for SurgeNetXL and 384\,px for OmniRAS, whose 1B-parameter ViT-g uses activation checkpointing.
A run takes 5.1--8.1\,h (SurgeNetXL) and 13.6\,h (OmniRAS) on four RTX PRO~6000 GPUs.
After training, the projector is discarded and $f$ is evaluated frozen.
\section{Experiments}
\label{sec:exp}

\begin{table*}[t]
  \centering
  \caption{\textbf{From each of three surgical encoders, \method has a higher $W$ on every benchmark and a higher mean score than the starting encoder and than video--text alignment.}
  $W$ is higher on all four benchmarks from all three encoders (12 of 12 encoder--benchmark pairs) against each of the two (sign test, $p = 0.0005$).
  Within a block, all rows start from the same encoder and share the narrated videos and the training settings; the first three rows differ only in the objective.
  Grey rows: \method with the positive pair drawn differently (\cref{sec:dose}).
  Top rows: published surgical vision--language encoders, for reference.
  $W\mkern-2.5mu$: concept preference; score: mean of the benchmark's official metrics (standard linear probe, all training videos), mean\,$\pm$\,std over five read-out initialisations of one training run; normalised: as in \cref{fig:teaser}; rank: among the three versions.
  Bold: best of the starting encoder, alignment and \method, by more than 0.05 (0.005 for $W\mkern-2.5mu$).
  Every single metric: \suppref{tab:mainfull}.}
  \label{tab:main}
  \setlength{\tabcolsep}{3.5pt}
  \resizebox{\linewidth}{!}{%
  \begin{tabular}{lcccccccccccc}
    \toprule
    & \multicolumn{2}{c}{CholecT50} & \multicolumn{2}{c}{SAR-RARP50} & \multicolumn{2}{c}{MultiBypass140} & \multicolumn{2}{c}{GynSurg} & Mean & \multicolumn{3}{c}{Mean of the 11 official metrics} \\
    \cmidrule(lr){2-3} \cmidrule(lr){4-5} \cmidrule(lr){6-7} \cmidrule(lr){8-9} \cmidrule(lr){10-10} \cmidrule(lr){11-13}
    Encoder & $W$ & score & $W$ & score & $W$ & score & $W$ & score & $W$ & plain $\uparrow$ & normalised $\uparrow$ & rank $\downarrow$ \\
    \midrule
\multicolumn{13}{l}{\textit{Published surgical vision--language encoders (reference)}} \\
SurgVLP~\cite{surgvlp} & 0.39 & 40.7\std{0.03} & 0.24 & 43.3\std{0.03} & 0.38 & 38.2\std{0.02} & 0.32 & 55.6\std{0.01} & 0.33 & 44.3\std{0.01} & 51.6\std{0.06} & -- \\
HecVL~\cite{hecvl} & 0.35 & 41.5\std{0.02} & 0.23 & 47.4\std{0.02} & 0.51 & 39.8\std{0.03} & 0.32 & 59.3\std{0.02} & 0.35 & 46.4\std{0.02} & 61.1\std{0.05} & -- \\
PeskaVLP~\cite{peskavlp} & 0.53 & 46.3\std{0.01} & 0.33 & 50.0\std{0.07} & 0.63 & 42.5\std{0.02} & 0.45 & 61.1\std{0.01} & 0.48 & 49.6\std{0.01} & 74.5\std{0.04} & -- \\
RASO~\cite{raso} & 0.33 & 49.6\std{0.02} & 0.22 & 48.1\std{0.08} & 0.31 & 46.2\std{0.02} & 0.38 & 58.1\std{0.02} & 0.31 & 50.9\std{0.01} & 75.8\std{0.03} & -- \\
\midrule
SurgeNetXL-DINOv2 & 0.06 & 49.3\std{0.00} & 0.07 & 49.2\std{0.01} & 0.10 & 50.4\std{0.00} & 0.15 & 62.3\std{0.01} & 0.10 & 53.2\std{0.00} & 85.2\std{0.01} & 2.45 \\
\quad + video--text alignment & 0.22 & 49.4\std{0.00} & 0.13 & 48.8\std{0.03} & 0.30 & 52.0\std{0.00} & 0.33 & \textbf{63.9\std{0.01}} & 0.25 & 54.0\std{0.01} & 88.5\std{0.03} & 2.09 \\
\quad + \method (ours) & \textbf{0.40} & \textbf{52.3\std{0.01}} & \textbf{0.17} & 49.2\std{0.03} & \textbf{0.50} & \textbf{52.9\std{0.00}} & \textbf{0.42} & 62.7\std{0.01} & \textbf{0.37} & \textbf{55.0\std{0.01}} & \textbf{92.1\std{0.03}} & \textbf{1.45} \\
\quad\quad {\color{black!55}100\% same video} & {\color{black!55}0.10} & {\color{black!55}39.7\std{0.03}} & {\color{black!55}0.15} & {\color{black!55}46.0\std{0.01}} & {\color{black!55}0.03} & {\color{black!55}44.7\std{0.01}} & {\color{black!55}0.10} & {\color{black!55}56.1\std{0.01}} & {\color{black!55}0.09} & {\color{black!55}46.1\std{0.01}} & {\color{black!55}57.8\std{0.04}} & {\color{black!55}--} \\
\quad\quad {\color{black!55}50\% same video} & {\color{black!55}0.20} & {\color{black!55}50.4\std{0.01}} & {\color{black!55}0.11} & {\color{black!55}48.9\std{0.04}} & {\color{black!55}0.14} & {\color{black!55}51.8\std{0.00}} & {\color{black!55}0.20} & {\color{black!55}63.9\std{0.01}} & {\color{black!55}0.16} & {\color{black!55}54.3\std{0.01}} & {\color{black!55}90.6\std{0.03}} & {\color{black!55}--} \\
\quad\quad {\color{black!55}random clip} & {\color{black!55}0.22} & {\color{black!55}48.8\std{0.01}} & {\color{black!55}0.13} & {\color{black!55}48.4\std{0.01}} & {\color{black!55}0.26} & {\color{black!55}49.6\std{0.16}} & {\color{black!55}0.23} & {\color{black!55}58.3\std{0.06}} & {\color{black!55}0.21} & {\color{black!55}51.6\std{0.05}} & {\color{black!55}78.8\std{0.16}} & {\color{black!55}--} \\
\quad\quad {\color{black!55}nearest caption} & {\color{black!55}0.29} & {\color{black!55}50.5\std{0.00}} & {\color{black!55}0.16} & {\color{black!55}49.3\std{0.10}} & {\color{black!55}0.38} & {\color{black!55}53.9\std{0.00}} & {\color{black!55}0.48} & {\color{black!55}65.6\std{0.01}} & {\color{black!55}0.33} & {\color{black!55}55.4\std{0.01}} & {\color{black!55}95.3\std{0.07}} & {\color{black!55}--} \\
\midrule
SurgeNetXL-DINOv3 & 0.54 & 52.5\std{0.01} & 0.24 & 46.5\std{0.04} & 0.57 & 49.1\std{0.02} & 0.26 & 58.0\std{0.03} & 0.40 & 52.5\std{0.02} & 80.5\std{0.06} & 2.73 \\
\quad + video--text alignment & 0.55 & \textbf{53.9\std{0.01}} & 0.27 & 44.5\std{0.01} & 0.72 & \textbf{50.3\std{0.01}} & 0.31 & 61.0\std{0.00} & 0.46 & 54.0\std{0.01} & 86.8\std{0.03} & 2.00 \\
\quad + \method (ours) & \textbf{0.64} & 53.4\std{0.01} & \textbf{0.30} & \textbf{49.2\std{0.03}} & \textbf{0.78} & 50.1\std{0.01} & \textbf{0.54} & \textbf{62.7\std{0.01}} & \textbf{0.57} & \textbf{54.6\std{0.01}} & \textbf{90.4\std{0.03}} & \textbf{1.27} \\
\quad\quad {\color{black!55}100\% same video} & {\color{black!55}0.27} & {\color{black!55}49.6\std{0.01}} & {\color{black!55}0.16} & {\color{black!55}45.6\std{0.09}} & {\color{black!55}0.39} & {\color{black!55}51.0\std{0.01}} & {\color{black!55}0.11} & {\color{black!55}58.7\std{0.15}} & {\color{black!55}0.23} & {\color{black!55}52.1\std{0.04}} & {\color{black!55}79.8\std{0.17}} & {\color{black!55}--} \\
\quad\quad {\color{black!55}50\% same video} & {\color{black!55}0.41} & {\color{black!55}53.1\std{0.01}} & {\color{black!55}0.17} & {\color{black!55}49.2\std{0.08}} & {\color{black!55}0.52} & {\color{black!55}51.9\std{0.02}} & {\color{black!55}0.16} & {\color{black!55}63.3\std{0.21}} & {\color{black!55}0.31} & {\color{black!55}55.2\std{0.04}} & {\color{black!55}94.3\std{0.15}} & {\color{black!55}--} \\
\quad\quad {\color{black!55}random clip} & {\color{black!55}0.57} & {\color{black!55}52.0\std{0.00}} & {\color{black!55}0.24} & {\color{black!55}49.0\std{0.08}} & {\color{black!55}0.61} & {\color{black!55}48.5\std{0.00}} & {\color{black!55}0.23} & {\color{black!55}58.0\std{0.01}} & {\color{black!55}0.41} & {\color{black!55}52.4\std{0.01}} & {\color{black!55}80.6\std{0.05}} & {\color{black!55}--} \\
\quad\quad {\color{black!55}nearest caption} & {\color{black!55}0.58} & {\color{black!55}52.3\std{0.01}} & {\color{black!55}0.31} & {\color{black!55}44.9\std{0.03}} & {\color{black!55}0.76} & {\color{black!55}50.7\std{0.01}} & {\color{black!55}0.43} & {\color{black!55}60.2\std{0.02}} & {\color{black!55}0.52} & {\color{black!55}53.3\std{0.01}} & {\color{black!55}84.0\std{0.03}} & {\color{black!55}--} \\
\midrule
OmniRAS & 0.41 & 44.1\std{0.01} & 0.36 & 57.3\std{0.06} & 0.30 & 42.5\std{0.02} & 0.43 & 68.1\std{0.01} & 0.38 & 51.4\std{0.01} & 85.9\std{0.04} & 2.73 \\
\quad + video--text alignment & 0.54 & 50.6\std{0.02} & 0.32 & 52.4\std{0.03} & 0.63 & \textbf{47.6\std{0.01}} & 0.61 & 69.9\std{0.01} & 0.52 & 55.2\std{0.00} & 98.3\std{0.01} & 1.82 \\
\quad + \method (ours) & \textbf{0.60} & \textbf{51.0\std{0.02}} & \textbf{0.41} & \textbf{58.0\std{0.01}} & \textbf{0.74} & 45.8\std{0.01} & \textbf{0.67} & \textbf{71.6\std{0.03}} & \textbf{0.60} & \textbf{55.9\std{0.01}} & \textbf{102.5\std{0.05}} & \textbf{1.45} \\
\quad\quad {\color{black!55}100\% same video} & {\color{black!55}0.13} & {\color{black!55}36.8\std{0.02}} & {\color{black!55}0.23} & {\color{black!55}48.7\std{0.03}} & {\color{black!55}0.11} & {\color{black!55}39.3\std{0.04}} & {\color{black!55}0.12} & {\color{black!55}60.2\std{0.02}} & {\color{black!55}0.15} & {\color{black!55}45.0\std{0.01}} & {\color{black!55}59.1\std{0.04}} & {\color{black!55}--} \\
\quad\quad {\color{black!55}50\% same video} & {\color{black!55}0.37} & {\color{black!55}44.1\std{0.02}} & {\color{black!55}0.33} & {\color{black!55}54.6\std{0.01}} & {\color{black!55}0.42} & {\color{black!55}45.8\std{0.01}} & {\color{black!55}0.35} & {\color{black!55}67.9\std{0.03}} & {\color{black!55}0.37} & {\color{black!55}52.0\std{0.01}} & {\color{black!55}86.9\std{0.04}} & {\color{black!55}--} \\
\quad\quad {\color{black!55}random clip} & {\color{black!55}0.37} & {\color{black!55}41.8\std{0.01}} & {\color{black!55}0.35} & {\color{black!55}56.7\std{0.01}} & {\color{black!55}0.36} & {\color{black!55}41.1\std{0.02}} & {\color{black!55}0.42} & {\color{black!55}64.2\std{0.01}} & {\color{black!55}0.37} & {\color{black!55}49.1\std{0.01}} & {\color{black!55}76.7\std{0.03}} & {\color{black!55}--} \\
\quad\quad {\color{black!55}nearest caption} & {\color{black!55}0.54} & {\color{black!55}47.5\std{0.03}} & {\color{black!55}0.44} & {\color{black!55}54.6\std{0.04}} & {\color{black!55}0.75} & {\color{black!55}45.7\std{0.01}} & {\color{black!55}0.62} & {\color{black!55}70.0\std{0.11}} & {\color{black!55}0.59} & {\color{black!55}53.8\std{0.04}} & {\color{black!55}93.4\std{0.23}} & {\color{black!55}--} \\
    \bottomrule
  \end{tabular}}
\end{table*}

The experiments answer five questions: which positive pairs raise $W$ (\cref{sec:dose}), what a higher $W$ gives with all labels (\cref{sec:plugin}) and with labels from few patients (\cref{sec:fewlabel}), how \method compares with video--text alignment (\cref{sec:align}), and how much each of the two loses of what the narration does not say (\cref{sec:unsaid}).

\subsection{Setup}
\label{sec:setup}
\paragraph{Benchmarks and read-out.}
We evaluate frozen features on four public benchmarks with their official splits and metrics: triplet recognition on CholecT50~\cite{cholect50} (mAP of instruments, verbs, targets and their triplets, IVT), action recognition on SAR-RARP50~\cite{sarrarp50}, phase, step and bleeding recognition on MultiBypass140~\cite{multibypass}, and action, bleeding and smoke recognition on GynSurg~\cite{gynsurg}.
The read-out is the same for every encoder: a linear classifier on 8-frame clip features, with its weight decay chosen on the validation split (clip sampling per benchmark: \suppref{sec:supp_eval}).
We report the mean and standard deviation over five read-out initialisations; each encoder is trained once.
Every comparison of two versions counts cells (encoder $\times$ metric, and $\times\,k$ with few labels), and its $p$ is from the two-sided sign test~\cite{demsar2006}: a difference below half of the last printed digit (0.05 points for a metric, 0.005 for $W\mkern-2.5mu$) is a tie, and ties are split evenly between the two versions. The test assumes independent cells; ours share encoders and benchmarks, so $p$ summarises how consistent a difference is across them.
\Cref{tab:main} shows one score per benchmark, the mean of its official metrics (CholecT50: instrument, verb, target and triplet mAP; MultiBypass140: phase, step and bleeding F1; GynSurg: action accuracy, bleeding F1 and smoke F1; SAR-RARP50: its official score), and the mean over all 11 metrics; every single metric is in \suppref{tab:mainfull}.
The \emph{main metric} of a benchmark is CholecT50 IVT mAP, the SAR-RARP50 score, MultiBypass140 step F1 and GynSurg action accuracy.
$W$ is the mean over the four benchmarks (\cref{sec:diag}).
For \cref{sec:unsaid} we add phase recognition on Cataract-LMM~\cite{cataractlmm}, 150 videos of cataract surgery, a specialty that the narration does not cover; we found no video lists of a split in the released data and use four-fold cross-validation (\suppref{sec:supp_align}).

\paragraph{Encoders.}
\method continues three surgical self-supervised encoders: SurgeNetXL~\cite{surgenet} with DINOv2 and with DINOv3 initialisation, and OmniRAS~\cite{omniras}, a V-JEPA~2.1 ViT-g continued on robot-assisted and laparoscopic surgery.
SurgeNetXL saw videos of the CholecT50 and MultiBypass140 test sets during pretraining~\cite{surgenet} and OmniRAS saw MultiBypass140 and GynSurg~\cite{omniras}, so we compare every encoder only with itself before and after training.
Language-supervised encoders are not used as starting points, because their features were already shaped by text.

\paragraph{Baselines.}
We compare each encoder after \method with three baselines.
(i) The starting encoder shows what the fine-tuning adds.
(ii) Video--text alignment is the standard way to train with narration~\cite{surgvlp,hecvl,peskavlp}, and therefore the direct alternative for the same videos and captions: we align each clip with a frozen text embedding of its caption (a SigLIP-style loss); the text encoder is kept frozen, as in earlier vision--language pre-training on limited paired data~\cite{mflag,flame}.
(iii) \method with the positive pair drawn differently (same-video, random and caption-neighbour pairs) isolates the pair rule.
All versions of an encoder start from the same weights and use the same narrated videos, clips per step, resolution, learning rate and number of steps, so alignment differs from \method only in the objective and the pair-rule versions only in the pairs.
The published surgical vision--language encoders~\cite{surgvlp,hecvl,peskavlp,raso} are listed for reference; they differ from ours in backbone and pretraining data.

\subsection{Which positive pairs raise $W$}
\label{sec:dose}

\textbf{The positive should share the concept and come from another patient: same-video positives lower $W\mkern-2.5mu$, to or below the starting encoder when every pair is from the same video, and random clips of another patient do not raise it as \method does.}
The grey rows of \cref{tab:main} change only how positive pairs are drawn (official metrics of every version: \suppref{tab:mainfull}).

\emph{Same patient.}
A same-video pair is a second segment of the anchor's video with the same concept, at least 8\,s away (74\,s at the median).
From every starting encoder, $W$ falls as the share of same-video pairs rises from 0\% (\method) to 50\% and 100\%: 0.37, 0.16 and 0.09 from SurgeNetXL-DINOv2, 0.57, 0.31 and 0.23 from SurgeNetXL-DINOv3, and 0.60, 0.37 and 0.15 from OmniRAS (starts 0.10, 0.40 and 0.38).
Before training, we fixed the prediction that $W$ would be lower than \method's on at least three of the four benchmarks; every run meets it.
With every pair from the same video, recognition falls as well: with all labels, three of the four main metrics of SurgeNetXL-DINOv3 are below \method (CholecT50 IVT 25.8 to 23.6, SAR-RARP50 49.2 to 45.6, GynSurg 62.2 to 57.7; \suppref{tab:mainfull}).

\emph{Another patient, no shared concept.}
Random clips of another video and channel leave $W$ below \method from every start (0.21, 0.41 and 0.37 vs.\ 0.37, 0.57 and 0.60), and \method is above them on 11, 10 and 11 of the 11 official metrics.
Clips with the nearest caption from another video and channel (text-embedding cosine, as in language-guided sampling~\cite{lgs}) come closer (0.33, 0.52 and 0.59); \method is above them on 9 of the 11 metrics from SurgeNetXL-DINOv3 and from OmniRAS, and on 4 from SurgeNetXL-DINOv2.

\subsection{Higher $W$ with all labels}
\label{sec:plugin}
\textbf{From each of the three encoders, \method raises $W$ on all four benchmarks (12 of 12 encoder--benchmark pairs, $p = 0.0005$) and improves 8, 11 and 10 of the 11 official metrics (29 of 33 encoder--metric pairs, $p < 10^{-5}$); the three encoders then score above the four published surgical vision--language encoders.}
\Cref{tab:main} compares each encoder before and after \method; every single metric is in \suppref{tab:mainfull}.
Averaged over the benchmarks, $W$ rises from 0.10 to 0.37 (SurgeNetXL-DINOv2), from 0.40 to 0.57 (SurgeNetXL-DINOv3) and from 0.38 to 0.60 (OmniRAS).
The four CholecT50 mAPs, the three MultiBypass140 metrics and GynSurg bleeding F1 improve from every start (eight metrics $\times$ three starts, 24 of 24; CholecT50 IVT $+0.8$ to $+4.9$, MultiBypass140 step F1 $+0.8$ to $+4.4$, GynSurg bleeding F1 $+4.9$ to $+10.0$).
SurgeNetXL-DINOv2 improves on 8 of the 11 metrics, SurgeNetXL-DINOv3 on all 11 and OmniRAS on 10 (\suppref{tab:mainfull}).
The three losses are on GynSurg action accuracy from SurgeNetXL-DINOv2 ($-2.0$) and on GynSurg smoke F1 from SurgeNetXL-DINOv2 ($-1.8$) and OmniRAS ($-1.2$); SAR-RARP50 is unchanged from SurgeNetXL-DINOv2.

After \method, the three encoders are above the published surgical vision--language encoders: their normalised mean over the 11 official metrics is 90.4 to 102.5 (80.5 to 85.9 before \method), against 51.6 (SurgVLP), 61.1 (HecVL), 74.5 (PeskaVLP) and 75.8 (RASO) (\cref{tab:main}), and they are higher in 121 of the 132 single comparisons (three encoders after \method, four published encoders, 11 metrics; \suppref{tab:mainfull}).

\subsection{$W$ and labels from few patients}
\label{sec:fewlabel}

\ifarxiv
\begin{figure*}[tp]
  \centering
  \includegraphics[width=\textwidth]{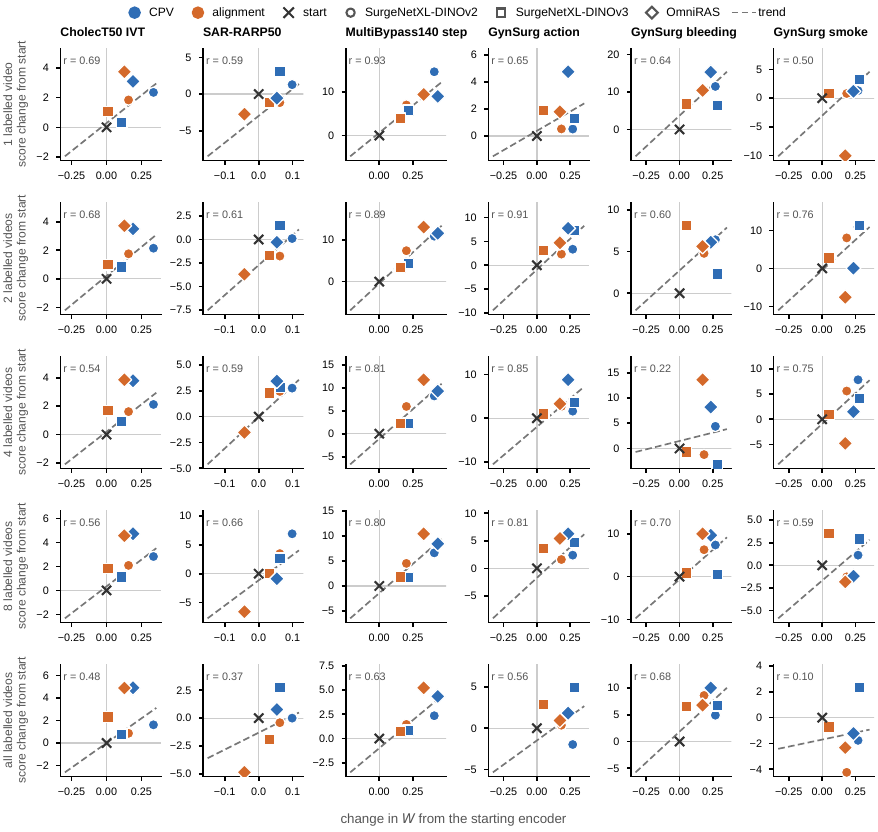}
  \vspace{-1.2em}
  \caption{\textbf{With few labelled patients, a higher $W$ goes with a higher score, and \method raises $W$ more than video--text alignment.}
  Each panel is one official metric (column) with the read-out trained on $k$ labelled training videos (row; last row: all videos).
  Both axes show the change from the starting encoder ($\times$): in the $W$ of the metric's benchmark ($x$) and in the test metric ($y$; mean of 5 draws of the $k$ videos, shared by all versions; std over the draws: \suppref{tab:fewver,tab:fewverb}).
  Blue: \method; orange: alignment.
  The dashed line and the Pearson $r$ use all 19 points of a panel: the starting encoder and every trained version of the three encoders, including the pair-rule versions of \cref{tab:main}, which are not drawn.
  With $k \leq 8$, \method is above its starting encoder in 67 of the 72 cases (three encoders $\times$ six metrics $\times$ four $k$; sign test, $p < 10^{-14}$) and above alignment in 50 ($p = 0.001$).}
  \label{fig:wscatter}
\end{figure*}
\fi

\textbf{With labels from few patients, a higher $W$ goes with a higher score, and more strongly than with all labels.}
A benchmark labels dozens of patients, but a new dataset or a rare event is often labelled in a few.
We keep the official splits and train the read-out on the labelled clips of $k \in \{1, 2, 4, 8\}$ randomly drawn training videos, with five draws per $k$; all versions of an encoder are read out on the same videos in each draw.
The $k$ videos are drawn from the training videos of the official split, 35 on CholecT50, 39 on SAR-RARP50 and 80 on MultiBypass140; on GynSurg, from the cases of the two training folds (54 to 57 for actions, 21 to 26 for bleeding and 14 to 24 for smoke).

\ifarxiv
Each panel of \cref{fig:wscatter} is one metric (the four main metrics and the two event metrics of GynSurg) and one $k$.
It holds 19 points: the starting encoder and the 18 trained versions of the three encoders, which differ only in how positive pairs are drawn (\cref{sec:dose}) or, for alignment, in the objective (\cref{sec:align}).
For each point, $x$ is the change in $W$ from the starting encoder and $y$ the change in score, and $r$ is the Pearson correlation over the 19 points of the panel.
With $k \leq 8$, $r$ is positive in all 24 panels (0.22 to 0.93) and higher than with all videos labelled (last row) in 21 of them; the three exceptions are GynSurg bleeding F1 with $k = 1, 2, 4$.
\fi
The fitted line is also steeper with few labels: per $+0.1$ of $W\mkern-2.5mu$, SAR-RARP50 gains 3.6 points with few labels (averaged over $k$) and 1.5 with all (other metrics, per-encoder fits: \suppref{sec:supp_few}).

\method has the highest mean $W$ from every start (\cref{tab:main}), and on the six metrics of \cref{fig:wscatter} it is above its starting encoder in 67 of the 72 few-label cells (three encoders, six metrics, four $k$; $p < 10^{-14}$).
The other five official metrics do not change this: averaged over all 11 and the four $k$, \method is 2.5 to 7.1 points above its starting encoder (\suppref{tab:fewmean}).
The 50\% same-video version of SurgeNetXL-DINOv3 shows the two label regimes on one encoder: its $W$ is 0.31 against 0.57 for \method, yet with all labels it scores as high on the four main metrics (27.1, 49.2, 55.0 and 60.2 vs.\ 25.8, 49.2, 53.4 and 62.2; \suppref{tab:mainfull}), and with one labelled video it is below \method on all four (\suppref{tab:fewver}).
This is consistent with a preference for the patient costing a probe trained on many patients less than one trained on few, where the patient cannot be averaged out.

\subsection{\method and video--text alignment}
\label{sec:align}

\begin{figure*}[t]
  \centering
  \includegraphics[width=\textwidth]{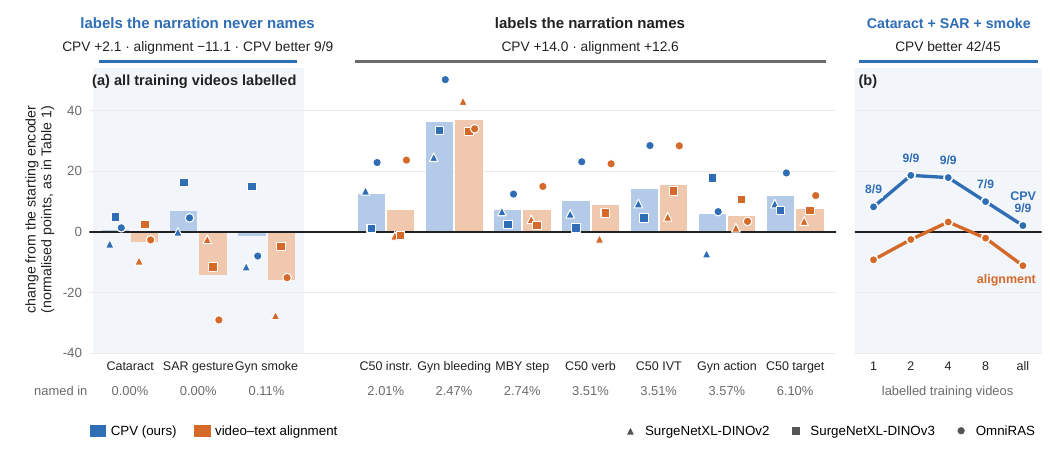}
  \vspace{-1.5em}
  \caption{\textbf{On labels that the narration never names, alignment falls below its starting encoder and \method stays close to it; more labels do not close the gap.}
  (a) Change of each official metric from the starting encoder with all labels, on the normalised scale of \cref{fig:teaser} (bar: mean over the three starting encoders; markers: each of them); metrics are ordered by how often the narration names their labels (\emph{named in}); on the three never-named ones, \method is above alignment from every starting encoder (three metrics $\times$ three encoders, 9 of 9; sign test, $p = 0.004$).
  (b) The three never-named metrics of (a) with the read-out trained on 1, 2, 4 or 8 labelled videos or on all; number: cases with \method above alignment, of the nine at each label budget (three metrics $\times$ three starting encoders); over the five budgets, 42 of 45, and 29 of 30 on the two benchmark metrics (sign test, $p < 10^{-7}$).
  Cataract: phase F1 on Cataract-LMM, a specialty outside the narration; C50: CholecT50; SAR: SAR-RARP50; MBY: MultiBypass140; Gyn: GynSurg.}
  \label{fig:named}
\end{figure*}

\begin{figure}[t]
  \centering
  \includegraphics[width=\linewidth]{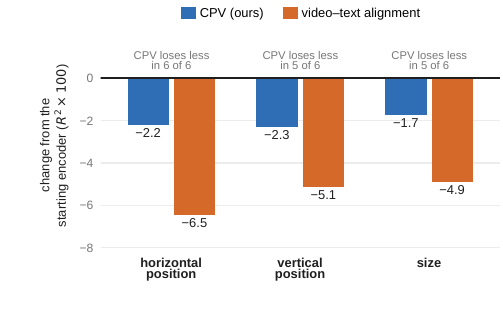}
  \vspace{-1.6em}
  \caption{\textbf{Instrument size and position, which no caption describes: \method loses less than alignment} (16 of the 18 single read-outs: three starting encoders $\times$ two datasets $\times$ three properties; sign test, $p = 0.001$).
  Change from the starting encoder of the read-out from frozen features (ridge regression, test $R^2 \times 100$; mean over the three starting encoders on SAR-RARP50 and CholecT50).}
  \label{fig:toolwhere}
\end{figure}

\textbf{From the same starting encoder, \method has a higher $W$ than video--text alignment on every benchmark and a higher mean score, by 0.6 to 1.0 points with all labels and by 0.9 to 2.6 with one to eight labelled videos.}
The alignment baseline (\cref{sec:setup}) changes the objective alone, from the same starting encoder.

\begin{table}[t]
  \centering
  \caption{\textbf{Where \method gains: every comparison in one place.}
  Mean difference in points over the three starting encoders and the metrics of the row; with few labels, also over $k = 1, 2, 4, 8$ labelled training videos and 5 draws.
  Won: cells with the higher score (encoder $\times$ metric, and $\times\,k$ with few labels); $p$: two-sided sign test over the cells, ties (difference below 0.05) split evenly~\cite{demsar2006}.
  Never named: SAR-RARP50 and GynSurg smoke F1, whose labels the narration almost never names (\cref{fig:named}).
  \textbf{Bold}: $p < 0.05$.
  Per metric and per encoder: \cref{tab:main} and \suppref{tab:mainfull,tab:fewmean,tab:alignfew}.}
  \label{tab:summary}
  \setlength{\tabcolsep}{3pt}
  \resizebox{\linewidth}{!}{%
  \begin{tabular}{llcccccc}
    \toprule
    & & \multicolumn{3}{c}{\method $-$ starting encoder} & \multicolumn{3}{c}{\method $-$ alignment} \\
    \cmidrule(lr){3-5} \cmidrule(lr){6-8}
    Labels & Metrics & mean & won & $p$ & mean & won & $p$ \\
    \midrule
All labels & all 11 official metrics & \textbf{+2.8} & 29 of 33 & $<10^{-5}$ & +0.8 & 21 of 33 & 0.08 \\
 & \quad 2 never named & +0.5 & 3 of 6 & 1.0 & \textbf{+2.9} & 6 of 6 & 0.03 \\
 & \quad the other 9 & \textbf{+3.3} & 26 of 27 & $<10^{-6}$ & +0.3 & 15 of 27 & 0.44 \\
\midrule
Few labels & all 11 official metrics & \textbf{+5.3} & 127 of 132 & $<10^{-30}$ & \textbf{+1.6} & 95 of 132 & $<10^{-6}$ \\
 & \quad 2 never named & \textbf{+2.8} & 20 of 24 & 0.002 & \textbf{+3.4} & 23 of 24 & $<10^{-5}$ \\
 & \quad the other 9 & \textbf{+5.9} & 107 of 108 & $<10^{-30}$ & \textbf{+1.2} & 72 of 108 & 0.0003 \\
    \bottomrule
  \end{tabular}}
\end{table}

Alignment has a lower $W$ than \method on all four benchmarks from every start (12 of 12, $p = 0.0005$; mean 0.25 vs.\ 0.37, 0.46 vs.\ 0.57 and 0.52 vs.\ 0.60).
With all labels, the comparison covers three starting encoders and 11 official metrics from four benchmarks, so we summarise each version of an encoder by its mean over the 11 metrics.
The metrics have different scales and are not directly commensurable~\cite{demsar2006}; we therefore report three standard aggregates (last columns of \cref{tab:main}): the plain mean, as in VTAB~\cite{vtab}; the mean after normalising each metric between a random and a reference level~\cite{mnih2015} (0: the untrained ViT-L; 100: the best of nine reference encoders, those of \cref{sec:diag} without V-JEPA~2.1 and OmniRAS; five read-out initialisations each); and the mean rank among the starting encoder, alignment and \method~\cite{demsar2006}.
\method has the best mean from every start under all three; in points, it is 0.6 to 1.0 above alignment (3.6 to 4.2 on the normalised scale).
\Cref{tab:summary} collects every comparison of \method with its starting encoder and with alignment.
With all labels, \method and alignment are close on nine of the 11 metrics ($+0.3$ points; ahead in 15 of the 27 encoder--metric pairs, three encoders $\times$ nine metrics, $p = 0.44$), and \method is ahead on the two whose labels the narration never names ($+2.9$ points; on both from all three encoders, 6 of 6, $p = 0.03$).
With one to eight labelled videos, each encoder--metric pair gives four cells, one per $k$, and \method is ahead on both groups: by 1.2 points on the nine (72 of the $27 \times 4 = 108$ cells, $p = 0.0003$) and by 3.4 points on the two never-named ones (23 of the $6 \times 4 = 24$ cells, $p < 10^{-5}$).
Over all 11 metrics it is higher in 42, 26 and 27 of the 44 cells per encoder (11 metrics $\times$ four $k$; 95 of 132 in total, $p < 10^{-6}$; \suppref{tab:fewmean,tab:alignfew}).
On the six metrics of \cref{fig:wscatter} (three encoders $\times$ six metrics $\times$ four $k$, 72 cells), alignment is above its starting encoder in 56 cells (\method: 67), and \method is above alignment in 50 ($p = 0.001$).

\subsection{What the narration does not say}
\label{sec:unsaid}

\textbf{Fine-tuning also changes what the pretrained encoder already had: video--text alignment loses useful information more easily than \method, especially information that a downstream task needs when the text does not mention its labels.}
Alignment is trained only towards what the narration says, whereas \method uses the narration only to choose which clips of two patients must agree.
We test this on labels that the narration leaves out.

\emph{Official metrics.}
For each official metric, we measure how often the narration of the same procedure names its labels (median share of narration segments with a keyword of the label).
Two metrics are almost never named, the suturing gestures of SAR-RARP50 (0.00\% of the segments) and smoke in GynSurg (0.11\%); the others are named in 0.7--6.1\% (\cref{fig:named}a).
On these two, alignment is below its starting encoder from every start (two metrics $\times$ three starts, 6 of 6 cases, by 0.4 to 4.9 points), and \method is above alignment from every start (6 of 6, by 0.4 to 5.6 points); on the normalised scale of \cref{fig:named}, the two change by $-15.1$ with alignment and by $+2.7$ with \method ($-2.4$ and $+0.5$ in points of the metrics themselves), while the named metrics rise with both.
We fixed this difference as a prediction after SurgeNetXL-DINOv3; it holds on the two other starts.
Labelling more patients does not close the gap (\cref{fig:named}b): over the five label budgets, \method is above alignment in 29 of the 30 cases (two metrics $\times$ three starts $\times$ five budgets; $p < 10^{-7}$), by 2.4 to 4.6 points at every budget, and alignment is below its starting encoder in 19 of them (\method: 6).

\emph{A specialty outside the narration.}
Cataract surgery is almost absent from the narration: 8 of the 41{,}766 captions, from two videos, show it, and 10 of the 12 surgical phases of Cataract-LMM are named in no caption.
On its phase recognition, \method is above alignment from every start (phase F1 $+2.1$, $+0.9$ and $+1.5$; pooled $+1.5$, 95\% interval over videos $[0.8, 2.3]$), as we predicted before extracting its features, and alignment is below its starting encoder from two of the three starts (\method: from one) (\cref{fig:named}a).
With one to eight labelled videos of Cataract-LMM, \method is above alignment in 10 of the 12 cases (three starts, four $k$; sign test, $p = 0.01$), by 2.3 points of phase F1 on average, and above its starting encoder in 12 of 12, while alignment stays at its starting encoder ($-0.1$) (\cref{fig:named}b).
Together with the two never-named benchmark metrics, the three change by $-11.1$ normalised points with alignment and by $+2.1$ with \method with all labels (\cref{fig:named}a).

\emph{Instrument properties.}
Spatial information is what self-supervised and self-distilled encoders are good at: they are the usual choice when spatial detail matters (\eg depth estimation and segmentation~\cite{dinov2}), whereas image--text pretraining tends to lack this spatial awareness~\cite{tips}.
The three starting encoders are self-supervised, so we test how much of their spatial information each fine-tuning destroys.
On SAR-RARP50 and CholecT50, we read from the frozen features three properties of the instruments that no caption describes: the share of the image they cover and their horizontal and vertical position, taken from segmentation masks.
Both trainings lose part of them relative to the starting encoder, and \method loses less than alignment (\cref{fig:toolwhere}): \method is above alignment from all three starts and in 16 of the 18 single read-outs (three starts $\times$ two datasets $\times$ three properties; $p = 0.001$), by 3.4 points of $R^2 \times 100$ (95\% interval over test videos $[1.2, 4.7]$), and in two of two further pairs of independently trained models.
The instruments of Cataract-LMM give the same order: \method is above alignment in 8 of the 9 read-outs (three starts $\times$ three properties), by 2.8 points ($[1.7, 3.9]$).
On the same clips, alignment does not lose what the narration names: the presence of the named instruments is read out as well as from the starting encoder (average precision $+1.4$ and $+0.2$ points).
One explanation is the objective: aligning a clip directly with its caption matches one global vector per clip with one per sentence, which needs neither the position nor the size of an instrument, and image--text training tends to lose such spatial information~\cite{tips}; \method matches two clips as images, as the self-supervised pretraining of the starting encoders does, and loses less of it.

More generally, alignment makes the caption the target, so its features move towards what is said about a video and away from what is not; the target of \method is the clip of another patient, which carries what the narrator did not say as well (details: \suppref{sec:supp_align}).
\section{Limitations and Conclusion}
\label{sec:conclusion}

In this paper, we asked which information dominates the features of surgical vision encoders, and how the surgical concept can be made easier to read out when few patients are labelled.
With the concept preference $W\mkern-2.5mu$, we found that most encoders, general or surgical, place a clip nearer to a different concept of the same patient than to the same concept of another patient, and that the standard many-patient linear probe does not show it.
A low $W$ does not make an encoder weak; it concerns accessibility: with few labelled patients, a higher $W$ goes with a higher score.
We proposed cross-patient concept views (\method), which fine-tune a pretrained encoder on pairs of clips that share a concept, selected by narration, but come from different patients.
On three surgical self-supervised encoders, \method raises the concept preference and the recognition, with labels from many patients and from few, and loses less of what the narration does not name than video--text alignment.

\paragraph{Limitations and future work.}
We study encoders from the two common ways of training, self-supervision and language alignment, and apply \method to self-supervised encoders only; the study does not cover all surgical encoders.
\method also takes its concepts from narration and defines a good view as two clips that share such a concept.
Whether this is the best choice for every surgical task is open: future work should study more tasks of clinical need systematically, and how good views should be built for them.
{
    \footnotesize
    \setlength{\bibsep}{0pt plus 0.5pt}
    \bibliographystyle{ieeenat_fullname}
    \bibliography{main}

@article{medaug,
  title={{MedAug: Contrastive learning leveraging patient metadata improves representations for chest X-ray interpretation}},
  author={Yen Nhi Truong Vu and Richard Wang and Niranjan Balachandar and others},
  journal={arXiv preprint arXiv:2102.10663},
  year={2021}
}

@article{scalp,
  title={{SCALP -- Supervised Contrastive Learning for Cardiopulmonary Disease Classification and Localization in Chest X-rays using Patient Metadata}},
  author={Ajay Jaiswal and Tianhao Li and Cyprian Zander and others},
  journal={arXiv preprint arXiv:2110.14787},
  year={2021}
}

@article{maierhein2022sds,
  title={{Surgical Data Science -- from Concepts toward Clinical Translation}},
  author={Lena Maier-Hein and Matthias Eisenmann and Duygu Sarikaya and others},
  journal={arXiv preprint arXiv:2011.02284},
  year={2020}
}

@article{ramesh2023dissecting,
  title={{Dissecting Self-Supervised Learning Methods for Surgical Computer Vision}},
  author={Sanat Ramesh and Vinkle Srivastav and Deepak Alapatt and others},
  journal={arXiv preprint arXiv:2207.00449},
  year={2022}
}

@article{surgnarrator,
  title={{SurgNarrator: A Generative Retrieval Framework for Surgical Video Understanding}},
  author={Yuqing Feng and Jiawei Ma and Kevin Qinghong Lin and others},
  journal={arXiv preprint arXiv:2608.04676},
  year={2026}
}

@article{hypervlp,
  title={{HyperVLP: Enhancing Hierarchical Surgical Video-Language Pre-training in Hyperbolic Space}},
  author={Yaojun Hu and Kun Yuan and Nassir Navab and others},
  journal={arXiv preprint arXiv:2606.31245},
  year={2026}
}

@article{peskavlp,
  title={{Procedure-Aware Surgical Video-language Pretraining with Hierarchical Knowledge Augmentation}},
  author={Kun Yuan and Vinkle Srivastav and Nassir Navab and others},
  journal={arXiv preprint arXiv:2410.00263},
  year={2024}
}

@article{surgvlp,
  title={{Learning Multi-modal Representations by Watching Hundreds of Surgical Video Lectures}},
  author={Kun Yuan and Vinkle Srivastav and Tong Yu and others},
  journal={arXiv preprint arXiv:2307.15220},
  year={2023}
}

@article{poscl,
  title={{Positional Contrastive Learning for Volumetric Medical Image Segmentation}},
  author={Dewen Zeng and Yawen Wu and Xinrong Hu and others},
  journal={arXiv preprint arXiv:2106.09157},
  year={2021}
}

@article{medclip,
  title={{MedCLIP: Contrastive Learning from Unpaired Medical Images and Text}},
  author={Zifeng Wang and Zhenbang Wu and Dinesh Agarwal and others},
  journal={arXiv preprint arXiv:2210.10163},
  year={2022}
}

@article{yu2019tiny,
  title={{Learning from a tiny dataset of manual annotations: a teacher/student approach for surgical phase recognition}},
  author={Tong Yu and Didier Mutter and Jacques Marescaux and others},
  journal={arXiv preprint arXiv:1812.00033},
  year={2018}
}

@article{spa,
  title={{Recognizing Surgical Phases Anywhere: Few-Shot Test-time Adaptation and Task-graph Guided Refinement}},
  author={Kun Yuan and Tingxuan Chen and Shi Li and others},
  journal={arXiv preprint arXiv:2506.20254},
  year={2025}
}

@article{acrossor,
  title={{Adaptation of Surgical Activity Recognition Models Across Operating Rooms}},
  author={Ali Mottaghi and Aidean Sharghi and Serena Yeung and others},
  journal={arXiv preprint arXiv:2207.03083},
  year={2022}
}

@article{surgvista,
  title={{Large-scale Self-supervised Video Foundation Model for Intelligent Surgery}},
  author={Shu Yang and Fengtao Zhou and Leon Mayer and others},
  journal={arXiv preprint arXiv:2506.02692},
  year={2025}
}

@article{supcon,
  title={{Supervised Contrastive Learning}},
  author={Prannay Khosla and Piotr Teterwak and Chen Wang and others},
  journal={arXiv preprint arXiv:2004.11362},
  year={2020}
}

@article{infomin,
  title={{What Makes for Good Views for Contrastive Learning?}},
  author={Yonglong Tian and Chen Sun and Ben Poole and others},
  journal={arXiv preprint arXiv:2005.10243},
  year={2020}
}

@article{nnclr,
  title={{With a Little Help from My Friends: Nearest-Neighbor Contrastive Learning of Visual Representations}},
  author={Debidatta Dwibedi and Yusuf Aytar and Jonathan Tompson and others},
  journal={arXiv preprint arXiv:2104.14548},
  year={2021}
}

@article{debiased,
  title={{Debiased Contrastive Learning}},
  author={Ching-Yao Chuang and Joshua Robinson and Lin Yen-Chen and others},
  journal={arXiv preprint arXiv:2007.00224},
  year={2020}
}

@article{fnc,
  title={{Boosting Contrastive Self-Supervised Learning with False Negative Cancellation}},
  author={Tri Huynh and Simon Kornblith and Matthew R. Walter and others},
  journal={arXiv preprint arXiv:2011.11765},
  year={2020}
}

@article{arora2019,
  title={{A Theoretical Analysis of Contrastive Unsupervised Representation Learning}},
  author={Sanjeev Arora and Hrishikesh Khandeparkar and Mikhail Khodak and others},
  journal={arXiv preprint arXiv:1902.09229},
  year={2019}
}

@article{byol,
  title={{Bootstrap your own latent: A new approach to self-supervised Learning}},
  author={Jean-Bastien Grill and Florian Strub and Florent Altché and others},
  journal={arXiv preprint arXiv:2006.07733},
  year={2020}
}

@article{vicreg,
  title={{VICReg: Variance-Invariance-Covariance Regularization for Self-Supervised Learning}},
  author={Adrien Bardes and Jean Ponce and Yann LeCun},
  journal={arXiv preprint arXiv:2105.04906},
  year={2021}
}

@article{lejepa,
  title={{LeJEPA: Provable and Scalable Self-Supervised Learning Without the Heuristics}},
  author={Randall Balestriero and Yann LeCun},
  journal={arXiv preprint arXiv:2511.08544},
  year={2025}
}

@article{vjepa2,
  title={{V-JEPA 2: Self-Supervised Video Models Enable Understanding, Prediction and Planning}},
  author={Mido Assran and Adrien Bardes and David Fan and others},
  journal={arXiv preprint arXiv:2506.09985},
  year={2025}
}

@article{vjepa21,
  title={{V-JEPA 2.1: Unlocking Dense Features in Video Self-Supervised Learning}},
  author={Lorenzo Mur-Labadia and Matthew Muckley and Amir Bar and others},
  journal={arXiv preprint arXiv:2603.14482},
  year={2026}
}

@article{dinov2,
  title={{DINOv2: Learning Robust Visual Features without Supervision}},
  author={Maxime Oquab and Timothée Darcet and Théo Moutakanni and others},
  journal={arXiv preprint arXiv:2304.07193},
  year={2023}
}

@article{dinov3,
  title={{DINOv3}},
  author={Oriane Siméoni and Huy V. Vo and Maximilian Seitzer and others},
  journal={arXiv preprint arXiv:2508.10104},
  year={2025}
}

@article{surgenet,
  title={{Scaling up self-supervised learning for improved surgical foundation models}},
  author={Tim J. M. Jaspers and Ronald L. P. D. de Jong and Yiping Li and others},
  journal={arXiv preprint arXiv:2501.09436},
  year={2025}
}

@article{endofm,
  title={{Foundation Model for Endoscopy Video Analysis via Large-scale Self-supervised Pre-train}},
  author={Zhao Wang and Chang Liu and Shaoting Zhang and others},
  journal={arXiv preprint arXiv:2306.16741},
  year={2023}
}

@article{hecvl,
  title={{HecVL: Hierarchical Video-Language Pretraining for Zero-shot Surgical Phase Recognition}},
  author={Kun Yuan and Vinkle Srivastav and Nassir Navab and others},
  journal={arXiv preprint arXiv:2405.10075},
  year={2024}
}

@article{raso,
  title={{Recognize Any Surgical Object: Unleashing the Power of Weakly-Supervised Data}},
  author={Jiajie Li and Brian R Quaranto and Chenhui Xu and others},
  journal={arXiv preprint arXiv:2501.15326},
  year={2025}
}

@article{surgatlas,
  title={{SurgAtlas: A Large-Scale Surgical Video-Language Dataset with 2,391 Hours of Open and Minimally Invasive Surgery}},
  author={Filippos Bellos and Andre S. Gala-Garza and Miaowei Wang and others},
  journal={arXiv preprint arXiv:2606.25905},
  year={2026}
}

@article{cholect50,
  title={{Rendezvous: Attention Mechanisms for the Recognition of Surgical Action Triplets in Endoscopic Videos}},
  author={Chinedu Innocent Nwoye and Tong Yu and Cristians Gonzalez and others},
  journal={arXiv preprint arXiv:2109.03223},
  year={2021}
}

@article{sarrarp50,
  title={{SAR-RARP50: Segmentation of surgical instrumentation and Action Recognition on Robot-Assisted Radical Prostatectomy Challenge}},
  author={Dimitrios Psychogyios and Emanuele Colleoni and Beatrice Van Amsterdam and others},
  journal={arXiv preprint arXiv:2401.00496},
  year={2023}
}

@article{multibypass,
  title={{Challenges in Multi-centric Generalization: Phase and Step Recognition in Roux-en-Y Gastric Bypass Surgery}},
  author={Joel L. Lavanchy and Sanat Ramesh and Diego Dall'Alba and others},
  journal={arXiv preprint arXiv:2312.11250},
  year={2023}
}

@article{gynsurg,
  title={{GynSurg: A Comprehensive Gynecology Laparoscopic Surgery Dataset}},
  author={Sahar Nasirihaghighi and Negin Ghamsarian and Leonie Peschek and others},
  journal={arXiv preprint arXiv:2506.11356},
  year={2025}
}

@article{shortcut,
  title={{Shortcut Learning in Deep Neural Networks}},
  author={Robert Geirhos and Jörn-Henrik Jacobsen and Claudio Michaelis and others},
  journal={arXiv preprint arXiv:2004.07780},
  year={2020}
}

@article{kugelgen,
  title={{Self-Supervised Learning with Data Augmentations Provably Isolates Content from Style}},
  author={Julius von Kügelgen and Yash Sharma and Luigi Gresele and others},
  journal={arXiv preprint arXiv:2106.04619},
  year={2021}
}

@article{dfr,
  title={{Last Layer Re-Training is Sufficient for Robustness to Spurious Correlations}},
  author={Polina Kirichenko and Pavel Izmailov and Andrew Gordon Wilson},
  journal={arXiv preprint arXiv:2204.02937},
  year={2022}
}

@article{qwen3,
  title={{Qwen3 Technical Report}},
  author={An Yang and Anfeng Li and Baosong Yang and others},
  journal={arXiv preprint arXiv:2505.09388},
  year={2025}
}

@article{zech2018, title={Variable generalization performance of a deep learning model to detect pneumonia in chest radiographs: A cross-sectional study}, volume={15}, DOI={10.1371/journal.pmed.1002683}, number={11}, journal={PLOS Medicine}, author={Zech, John R. and Badgeley, Marcus A. and Liu, Manway and others}, year={2018}, pages={e1002683} }

@article{degrave2021, title={AI for radiographic COVID-19 detection selects shortcuts over signal}, volume={3}, DOI={10.1038/s42256-021-00338-7}, number={7}, journal={Nature Machine Intelligence}, author={DeGrave, Alex J. and Janizek, Joseph D. and Lee, Su-In}, year={2021}, pages={610–619} }

@article{nebbia2025, title={Re-identification of patients from imaging features extracted by foundation models}, volume={8}, DOI={10.1038/s41746-025-01801-0}, number={1}, journal={npj Digital Medicine}, author={Nebbia, Giacomo and Kumar, Sourav and McNamara, Stephen Michael and others}, year={2025} }

@article{endovit, title={EndoViT: pretraining vision transformers on a large collection of endoscopic images}, volume={19}, DOI={10.1007/s11548-024-03091-5}, number={6}, journal={International Journal of Computer Assisted Radiology and Surgery}, author={Batić, Dominik and Holm, Felix and Özsoy, Ege and others}, year={2024}, pages={1085–1091} }

@article{omniras,
  title={{OmniRAS: Standardizing Foundation Model Training and Evaluation in Robot-Assisted Surgery}},
  author={Leonardo Borgioli and Neil Getty and Wenli Xiu and others},
  journal={arXiv preprint arXiv:2608.31048},
  year={2026}
}

@inproceedings{mflag,
  title={{M-FLAG}: Medical Vision-Language Pre-training with Frozen Language Models and Latent Space Geometry Optimization},
  author={Liu, Che and Cheng, Sibo and Chen, Chen and Qiao, Mengyun and Zhang, Weitong and Shah, Anand and Bai, Wenjia and Arcucci, Rossella},
  booktitle={Medical Image Computing and Computer Assisted Intervention -- MICCAI 2023},
  publisher={Springer Nature Switzerland},
  pages={637--647},
  year={2023},
  doi={10.1007/978-3-031-43907-0_61}
}

@inproceedings{flame,
  title={{FLAME}: Frozen Large Language Models Enable Data-Efficient Language-Image Pre-training},
  author={Cao, Anjia and Wei, Xing and Ma, Zhiheng},
  booktitle={2025 IEEE/CVF Conference on Computer Vision and Pattern Recognition (CVPR)},
  pages={4080--4090},
  year={2025},
  doi={10.1109/cvpr52734.2025.00386}
}

@article{santurkar2022caption,
  title={{Is a Caption Worth a Thousand Images? A Controlled Study for Representation Learning}},
  author={Shibani Santurkar and Yann Dubois and Rohan Taori and others},
  journal={arXiv preprint arXiv:2207.07635},
  year={2022}
}

@article{tong2024eyes,
  title={{Eyes Wide Shut? Exploring the Visual Shortcomings of Multimodal LLMs}},
  author={Shengbang Tong and Zhuang Liu and Yuexiang Zhai and others},
  journal={arXiv preprint arXiv:2401.06209},
  year={2024}
}

@article{yuksekgonul2023bow,
  title={{When and why vision-language models behave like bags-of-words, and what to do about it?}},
  author={Mert Yuksekgonul and Federico Bianchi and Pratyusha Kalluri and others},
  journal={arXiv preprint arXiv:2210.01936},
  year={2023}
}

@article{demsar2006,
  title={Statistical Comparisons of Classifiers over Multiple Data Sets},
  author={Dem{\v{s}}ar, Janez},
  journal={Journal of Machine Learning Research},
  volume={7},
  pages={1--30},
  year={2006}
}

@article{mnih2015,
  title={Human-level control through deep reinforcement learning},
  author={Mnih, Volodymyr and Kavukcuoglu, Koray and Silver, David and Rusu, Andrei A. and Veness, Joel and Bellemare, Marc G. and Graves, Alex and Riedmiller, Martin and Fidjeland, Andreas K. and Ostrovski, Georg and Petersen, Stig and Beattie, Charles and Sadik, Amir and Antonoglou, Ioannis and King, Helen and Kumaran, Dharshan and Wierstra, Daan and Legg, Shane and Hassabis, Demis},
  journal={Nature},
  volume={518},
  number={7540},
  pages={529--533},
  year={2015}
}

@article{vtab,
  title={A Large-scale Study of Representation Learning with the Visual Task Adaptation Benchmark},
  author={Zhai, Xiaohua and Puigcerver, Joan and Kolesnikov, Alexander and Ruyssen, Pierre and Riquelme, Carlos and Lucic, Mario and Djolonga, Josip and Pinto, Andre Susano and Neumann, Maxim and Dosovitskiy, Alexey and Beyer, Lucas and Bachem, Olivier and Tschannen, Michael and Michalski, Marcin and Bousquet, Olivier and Gelly, Sylvain and Houlsby, Neil},
  journal={arXiv preprint arXiv:1910.04867},
  year={2019}
}

@inproceedings{lgs,
  title={Learning Visual Representations via Language-Guided Sampling},
  author={El Banani, Mohamed and Desai, Karan and Johnson, Justin},
  booktitle={Proceedings of the IEEE/CVF Conference on Computer Vision and Pattern Recognition (CVPR)},
  year={2023}
}

@article{cataractlmm,
  title={{Cataract-LMM Large-Scale Multi-Source Multi-Task Benchmark for Deep Learning in Surgical Video Analysis}},
  author={Mohammad Javad Ahmadi and Iman Gandomi and Parisa Abdi and others},
  journal={Scientific Data},
  volume={13},
  number={1},
  pages={1189},
  year={2026}
}

@article{xu2020usable,
  title={{A Theory of Usable Information Under Computational Constraints}},
  author={Yilun Xu and Shengjia Zhao and Jiaming Song and Russell Stewart and Stefano Ermon},
  journal={arXiv preprint arXiv:2002.10689},
  year={2020}
}

@article{whitney2020complexity,
  title={{Evaluating representations by the complexity of learning low-loss predictors}},
  author={William F. Whitney and Min Jae Song and David Brandfonbrener and Jaan Altosaar and Kyunghyun Cho},
  journal={arXiv preprint arXiv:2009.07368},
  year={2021}
}

@article{dubois2020dib,
  title={{Learning Optimal Representations with the Decodable Information Bottleneck}},
  author={Yann Dubois and Douwe Kiela and David J. Schwab and Ramakrishna Vedantam},
  journal={arXiv preprint arXiv:2009.12789},
  year={2021}
}

@article{achille2018invariance,
  title={{Emergence of Invariance and Disentanglement in Deep Representations}},
  author={Alessandro Achille and Stefano Soatto},
  journal={arXiv preprint arXiv:1706.01350},
  year={2018}
}

@article{tschannen2020mi,
  title={{On Mutual Information Maximization for Representation Learning}},
  author={Michael Tschannen and Josip Djolonga and Paul K. Rubenstein and Sylvain Gelly and Mario Lucic},
  journal={arXiv preprint arXiv:1907.13625},
  year={2020}
}

@article{voita2020mdl,
  title={{Information-Theoretic Probing with Minimum Description Length}},
  author={Elena Voita and Ivan Titov},
  journal={arXiv preprint arXiv:2003.12298},
  year={2020}
}

@article{moor2023gmai,
  title={{Foundation models for generalist medical artificial intelligence}},
  author={Michael Moor and Oishi Banerjee and Zahra Shakeri Hossein Abad and others},
  journal={Nature},
  volume={616},
  pages={259--265},
  year={2023}
}

@article{retfound,
  title={{A foundation model for generalizable disease detection from retinal images}},
  author={Yukun Zhou and Mark A. Chia and Siegfried K. Wagner and others},
  journal={Nature},
  volume={622},
  pages={156--163},
  year={2023}
}

@article{schmidgall2024,
  title={{General-purpose foundation models for increased autonomy in robot-assisted surgery}},
  author={Samuel Schmidgall and Ji Woong Kim and Alan Kuntz and Ahmed Ezzat Ghazi and Axel Krieger},
  journal={Nature Machine Intelligence},
  volume={6},
  pages={1275--1283},
  year={2024}
}

@article{clip,
  title={{Learning Transferable Visual Models From Natural Language Supervision}},
  author={Alec Radford and Jong Wook Kim and Chris Hallacy and others},
  journal={arXiv preprint arXiv:2103.00020},
  year={2021}
}

@article{gsvit,
  title={{General surgery vision transformer: A video pre-trained foundation model for general surgery}},
  author={Samuel Schmidgall and Ji Woong Kim and Jeffrey Jopling and Axel Krieger},
  journal={arXiv preprint arXiv:2403.05949},
  year={2024}
}

@article{tips,
  title={{TIPS: Text-Image Pretraining with Spatial awareness}},
  author={Kevis-Kokitsi Maninis and Kaifeng Chen and Soham Ghosh and Arjun Karpur and Koert Chen and Ye Xia and Bingyi Cao and Daniel Salz and Guangxing Han and Jan Dlabal and Dan Gnanapragasam and Mojtaba Seyedhosseini and Howard Zhou and Andre Araujo},
  journal={arXiv preprint arXiv:2410.16512},
  year={2025}
}

@article{stilz2026surge,
  title={A Surgical Foundation Model Reveals Task-Dependent Label Efficiency},
  author={Stilz, Florian Philipp and Arboit, Lorenzo and Srivastav, Vinkle and {CAMMA International Surgical Partners} and Marescaux, Jacques and Alfieri, Sergio and Mascagni, Pietro and Navab, Nassir and Padoy, Nicolas},
  journal={arXiv preprint arXiv:2609.31821},
  year={2026}
}

@article{eslami2026surgcbvr,
  title={{SurgCBVR}: A Multi-Domain Benchmark for Content-Based Surgical Video-to-Video Retrieval},
  author={Eslami, Mohammad and Moradi, Mousa and Ghamsarian, Negin and Zebardast, Nazlee and Lindsey, Jennifer L. and Wang, Sophia Y. and Sobrin, Lucia and Singh, Rishi P. and Elze, Tobias},
  journal={arXiv preprint arXiv:2611.23347},
  year={2026}
}

@inproceedings{cheng2026surgxbench,
  title={{SurgXBench}: Explainable Vision-Language Model Benchmark for Surgery},
  author={Cheng, Jiajun and Zhao, Xianwu and Liu, Sainan and Yu, Xiaofan and Prakash, Ravi and Codd, Patrick J. and Katz, Jonathan Elliott and Lin, Shan},
  booktitle={Proceedings of the IEEE/CVF Winter Conference on Applications of Computer Vision (WACV)},
  pages={8188--8198},
  year={2026}
}

@article{cheng2026trajpred,
  title={TrajPred: Trajectory-Conditioned Joint Embedding Prediction for Surgical Instrument-Tissue Interaction Recognition in Vision-Language Models},
  author={Cheng, Jiajun and Yu, Xiaofan and Tripathi, Subarna and Liu, Sainan and Lin, Shan},
  journal={arXiv preprint arXiv:2603.06999},
  year={2026}
}

@article{cheng2026latent,
  title={Latent-Action-Guided Video-Language Feature Learning for Surgical Instrument-Tissue Interaction Recognition},
  author={Cheng, Jiajun and Liu, Sainan and Tripathi, Subarna and Yu, Xiaofan and Lin, Shan},
  journal={arXiv preprint arXiv:2607.19889},
  year={2026}
}

@article{cheng2026pra,
  title={Toward Cross-Rubric Surgical Skill Assessment via Joint Embedding Prediction},
  author={Cheng, Jiajun and Abdul-Muhsin, Haidar M. and Choi, Juha and Lin, Shan},
  journal={arXiv preprint arXiv:2611.15125},
  year={2026}
}
}

\clearpage
\appendix
\twocolumn[{\centering\Large\bf Appendix\par\vspace{1.5em}}]

\paragraph{Where each result is.}
\emph{All labels}: $W$ and the 11 official metrics of every version of each encoder, \cref{tab:mainfull}.
\emph{Few labels}: every version, metric and $k$, \cref{tab:fewver,tab:fewverb}; \method against alignment for each metric, \cref{tab:alignfew}; means over the 11 metrics with $p$, \cref{tab:fewmean}.
\emph{What the narration does not name} (never-named metrics, Cataract-LMM, instrument properties): \cref{sec:supp_align}.
The summary of all comparisons is \cref{tab:summary} in the main text.

\section{Evaluation details}
\label{sec:supp_eval}
Every sample of the read-out is one clip of 8 frames, labelled at a single time $t$; frames are centre-cropped and resized to the input size of the encoder.
On the three benchmarks labelled frame by frame, the clip ends at $t$ and uses no later frame (at the start of a video, the first frame is repeated).
\emph{CholecT50}: the official split (35 / 5 / 10 training / validation / test videos) and 1-fps frames, 8 frames ending at each labelled second (7\,s), labelled with the triplets of that second; one clip per second for validation and test, one every 2\,s for training.
\emph{SAR-RARP50}: 8 frames at 2\,fps ending at $t$ (3.5\,s); one clip every 0.5\,s on test, and each 10-Hz test label takes the prediction of the nearest clip; one every 2\,s for training and validation (operations 36--40 of the official training set; 39 training, 5 validation and 10 test videos).
\emph{MultiBypass140}: fold 0 of the official five-fold split (80 / 20 / 40 training / validation / test videos); 8 frames at 2\,fps ending at each labelled second (3.5\,s); one clip per second on test, every 4\,s on validation and every 8\,s on training.
\emph{GynSurg} consists of trimmed segments with one label each: following~\cite{gynsurg}, 3-s windows with 1-s overlap inside each segment, with 8 frames spread evenly over the window; as no split is published, we use four folds grouped by case (weight decay chosen on one of the three training folds) and report the mean over the four test folds.
The clips for $W$ are built in the same way on all four benchmarks: 8 frames at 2\,fps, 4\,s centred on the labelled time (\cref{sec:diag}).
The linear classifier is trained with L-BFGS and its weight decay is chosen from a fixed grid on the validation split; with all labels it is trained from five random initialisations (weights drawn from $\mathcal{N}(0, 0.01^2)$), and with few labels from zero on each of the five draws of videos.

\section{All official test metrics}
\label{sec:supp_metrics}
\cref{tab:mainfull} lists $W$ and the 11 official test metrics of the four benchmarks for every version of the three encoders of \cref{tab:main} (the starting encoder, \method, its pair-rule variants and video--text alignment).

\begin{table*}[t]
  \centering
  \caption{\textbf{All labels: $W$ and the 11 official test metrics of every version of each encoder} (standard linear probe, all training videos; mean\,$\pm$\,std over five read-out initialisations).
  Within a block, all rows start from the same encoder and share the narrated videos and the training settings.
  Indented rows change only how positive pairs are drawn: 50\% or 100\% from the anchor's own video, random clips of another video and channel, or clips with the nearest caption (as in language-guided sampling~\cite{lgs}); alignment changes the objective (\cref{sec:align}).
  Top rows: published surgical vision--language encoders, for reference.
  $W\mkern-2.5mu$: mean over the four benchmarks.
  Bold: the best row of an encoder, by more than 0.05 (0.005 for $W\mkern-2.5mu$).}
  \label{tab:mainfull}
  \setlength{\tabcolsep}{2.5pt}
  \resizebox{\linewidth}{!}{%
  \begin{tabular}{lcccccccccccc}
    \toprule
    & & \multicolumn{4}{c}{CholecT50 mAP} & SAR-RARP50 & \multicolumn{3}{c}{MultiBypass140 F1} & \multicolumn{3}{c}{GynSurg} \\
    \cmidrule(lr){3-6} \cmidrule(lr){8-10} \cmidrule(lr){11-13}
    Encoder & $W$ & IVT & I & V & T & score & step & phase & bleeding & action acc. & bleeding F1 & smoke F1 \\
    \midrule
\multicolumn{13}{l}{\textit{Published surgical vision--language encoders (reference)}} \\
SurgVLP~\cite{surgvlp} & 0.33 & 17.8\std{0.03} & 63.3\std{0.07} & 46.5\std{0.04} & 35.0\std{0.01} & 43.3\std{0.03} & 35.7\std{0.02} & 52.5\std{0.04} & 26.4\std{0.03} & 53.8\std{0.02} & 52.4\std{0.00} & 60.7\std{0.04} \\
HecVL~\cite{hecvl} & 0.35 & 17.5\std{0.01} & 65.7\std{0.04} & 46.0\std{0.04} & 36.7\std{0.04} & 47.4\std{0.02} & 38.9\std{0.06} & 55.5\std{0.05} & 25.0\std{0.02} & 55.4\std{0.06} & 56.0\std{0.01} & 66.3\std{0.01} \\
PeskaVLP~\cite{peskavlp} & 0.48 & 21.0\std{0.01} & 73.8\std{0.02} & 51.4\std{0.02} & 38.8\std{0.02} & 50.0\std{0.07} & 40.6\std{0.02} & 56.1\std{0.06} & 30.7\std{0.04} & 56.1\std{0.02} & 57.2\std{0.00} & 69.9\std{0.01} \\
RASO~\cite{raso} & 0.31 & 23.4\std{0.01} & 78.5\std{0.04} & 57.1\std{0.03} & 39.6\std{0.01} & 48.1\std{0.08} & 45.5\std{0.02} & 60.1\std{0.07} & 32.9\std{0.01} & 60.6\std{0.06} & 46.7\std{0.00} & 67.0\std{0.02} \\
\midrule
SurgeNetXL-DINOv2 & 0.10 & 23.5\std{0.01} & 76.5\std{0.02} & 56.7\std{0.00} & 40.5\std{0.00} & 49.2\std{0.01} & 52.7\std{0.00} & 67.5\std{0.00} & 31.0\std{0.01} & 62.7\std{0.03} & 53.8\std{0.00} & \textbf{70.4\std{0.01}} \\
\quad + \method (ours) & \textbf{0.37} & 25.2\std{0.01} & \textbf{82.7\std{0.02}} & \textbf{58.7\std{0.00}} & 42.6\std{0.01} & 49.2\std{0.03} & \textbf{55.1\std{0.00}} & 68.3\std{0.00} & 35.3\std{0.01} & 60.7\std{0.05} & 58.8\std{0.00} & 68.6\std{0.02} \\
\quad\quad 50\% same-video pairs & 0.16 & 25.3\std{0.01} & 77.3\std{0.02} & 55.3\std{0.02} & 43.5\std{0.01} & 48.9\std{0.04} & 53.8\std{0.00} & 68.5\std{0.00} & 33.2\std{0.01} & 61.4\std{0.02} & 61.3\std{0.02} & 68.9\std{0.01} \\
\quad\quad 100\% same-video pairs & 0.09 & 16.1\std{0.03} & 60.7\std{0.04} & 45.1\std{0.07} & 36.9\std{0.02} & 46.0\std{0.01} & 43.3\std{0.02} & 61.0\std{0.00} & 29.7\std{0.01} & 56.5\std{0.02} & 53.5\std{0.02} & 58.4\std{0.04} \\
\quad\quad random cross-patient pairs & 0.21 & 23.5\std{0.01} & 76.4\std{0.00} & 53.9\std{0.00} & 41.5\std{0.02} & 48.4\std{0.01} & 50.3\std{0.49} & 66.2\std{0.01} & 32.4\std{0.01} & 57.0\std{0.19} & 50.3\std{0.00} & 67.5\std{0.00} \\
\quad\quad caption-neighbour pairs & 0.33 & \textbf{25.4\std{0.01}} & 77.0\std{0.00} & 56.1\std{0.01} & 43.5\std{0.01} & \textbf{49.3\std{0.10}} & 54.6\std{0.00} & \textbf{69.5\std{0.00}} & \textbf{37.5\std{0.01}} & \textbf{65.0\std{0.00}} & \textbf{63.3\std{0.03}} & 68.4\std{0.01} \\
\quad + video--text alignment & 0.25 & 24.4\std{0.00} & 75.9\std{0.00} & 55.9\std{0.00} & 41.3\std{0.01} & 48.8\std{0.03} & 54.2\std{0.00} & 69.2\std{0.00} & 32.6\std{0.00} & 63.1\std{0.03} & 62.4\std{0.00} & 66.1\std{0.01} \\
\midrule
SurgeNetXL-DINOv3 & 0.40 & 25.0\std{0.02} & 82.5\std{0.01} & 58.9\std{0.02} & 43.7\std{0.02} & 46.5\std{0.04} & 52.5\std{0.02} & 66.1\std{0.05} & 28.7\std{0.01} & 57.3\std{0.10} & 49.3\std{0.01} & 67.5\std{0.02} \\
\quad + \method (ours) & \textbf{0.57} & 25.8\std{0.01} & \textbf{83.0\std{0.01}} & 59.3\std{0.03} & 45.3\std{0.01} & 49.2\std{0.03} & 53.4\std{0.01} & 66.8\std{0.00} & 30.2\std{0.01} & \textbf{62.2\std{0.03}} & \textbf{56.0\std{0.00}} & 69.8\std{0.01} \\
\quad\quad 50\% same-video pairs & 0.31 & 27.1\std{0.02} & 80.8\std{0.02} & 58.9\std{0.02} & \textbf{45.6\std{0.02}} & 49.2\std{0.08} & \textbf{55.0\std{0.03}} & \textbf{68.3\std{0.00}} & \textbf{32.4\std{0.03}} & 60.2\std{0.63} & 55.3\std{0.01} & \textbf{74.5\std{0.00}} \\
\quad\quad 100\% same-video pairs & 0.23 & 23.6\std{0.00} & 78.2\std{0.02} & 53.4\std{0.01} & 43.1\std{0.01} & 45.6\std{0.09} & 53.7\std{0.01} & 67.1\std{0.02} & 32.2\std{0.01} & 57.7\std{0.46} & 51.6\std{0.00} & 66.8\std{0.01} \\
\quad\quad random cross-patient pairs & 0.41 & 25.2\std{0.01} & 81.9\std{0.01} & 57.9\std{0.01} & 43.0\std{0.01} & 49.0\std{0.08} & 51.5\std{0.00} & 66.8\std{0.00} & 27.2\std{0.01} & 56.8\std{0.06} & 48.8\std{0.03} & 68.4\std{0.02} \\
\quad\quad caption-neighbour pairs & 0.52 & 24.8\std{0.01} & 81.5\std{0.01} & 58.8\std{0.02} & 43.9\std{0.01} & 44.9\std{0.03} & 53.1\std{0.03} & 67.1\std{0.01} & 31.7\std{0.01} & 60.2\std{0.05} & 52.2\std{0.00} & 68.4\std{0.01} \\
\quad + video--text alignment & 0.46 & \textbf{27.3\std{0.01}} & 82.0\std{0.02} & \textbf{61.0\std{0.01}} & 45.2\std{0.04} & 44.5\std{0.01} & 53.3\std{0.02} & 66.4\std{0.01} & 31.2\std{0.01} & 60.2\std{0.00} & 55.9\std{0.01} & 66.8\std{0.01} \\
\midrule
OmniRAS & 0.38 & 19.3\std{0.01} & 64.9\std{0.01} & 52.6\std{0.01} & 39.7\std{0.01} & 57.3\std{0.06} & 41.8\std{0.05} & 55.4\std{0.01} & 30.3\std{0.01} & 66.7\std{0.03} & 58.3\std{0.00} & \textbf{79.3\std{0.01}} \\
\quad + \method (ours) & \textbf{0.60} & 24.2\std{0.04} & 75.3\std{0.02} & \textbf{60.5\std{0.01}} & \textbf{44.1\std{0.05}} & \textbf{58.0\std{0.01}} & 46.1\std{0.01} & 58.3\std{0.01} & 32.9\std{0.01} & \textbf{68.5\std{0.10}} & \textbf{68.3\std{0.01}} & 78.1\std{0.02} \\
\quad\quad 50\% same-video pairs & 0.37 & 18.9\std{0.05} & 66.3\std{0.03} & 52.4\std{0.02} & 38.6\std{0.02} & 54.6\std{0.01} & 45.4\std{0.03} & 58.8\std{0.00} & 33.1\std{0.02} & 63.3\std{0.07} & 63.8\std{0.03} & 76.5\std{0.01} \\
\quad\quad 100\% same-video pairs & 0.15 & 15.2\std{0.01} & 54.9\std{0.06} & 43.9\std{0.04} & 33.3\std{0.05} & 48.7\std{0.03} & 37.1\std{0.05} & 51.6\std{0.13} & 29.2\std{0.04} & 58.4\std{0.03} & 47.6\std{0.02} & 74.6\std{0.03} \\
\quad\quad random cross-patient pairs & 0.37 & 18.4\std{0.01} & 61.0\std{0.01} & 49.4\std{0.02} & 38.3\std{0.01} & 56.7\std{0.01} & 39.8\std{0.02} & 53.8\std{0.05} & 29.6\std{0.03} & 62.8\std{0.04} & 51.8\std{0.00} & 78.0\std{0.01} \\
\quad\quad caption-neighbour pairs & 0.59 & 20.9\std{0.02} & 70.6\std{0.03} & 56.2\std{0.04} & 42.3\std{0.03} & 54.6\std{0.04} & 46.7\std{0.03} & 59.2\std{0.01} & 31.1\std{0.04} & 65.5\std{0.04} & 67.7\std{0.00} & 76.7\std{0.30} \\
\quad + video--text alignment & 0.52 & 24.2\std{0.01} & \textbf{75.7\std{0.03}} & 60.2\std{0.02} & 42.4\std{0.02} & 52.4\std{0.03} & \textbf{47.0\std{0.02}} & \textbf{59.9\std{0.05}} & \textbf{35.8\std{0.00}} & 67.6\std{0.03} & 65.1\std{0.04} & 77.0\std{0.00} \\
    \bottomrule
  \end{tabular}}
\end{table*}

\section{Labels from few patients}
\label{sec:supp_few}
\begin{figure*}[t]
  \centering
  \includegraphics[width=\textwidth]{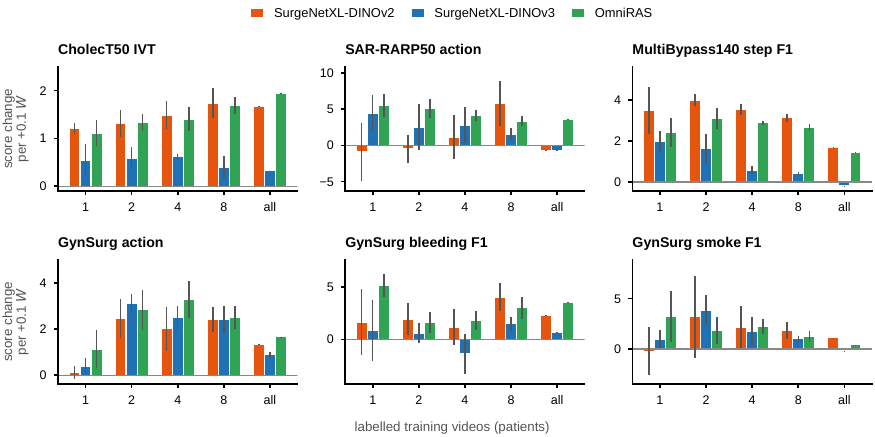}
  \vspace{-1.6em}
  \caption{\textbf{What $+0.1$ of $W$ is worth, by number of labelled patients: with $k \leq 8$ the slope is positive in 68 of the 72 fits (three encoders $\times$ six metrics $\times$ four $k$).}
  Bar: slope of an official test metric against the $W$ of its benchmark across the versions of one encoder (\cref{tab:mainfull}: the starting encoder, \method, its pair-rule versions and alignment), in points per $+0.1$ of $W\mkern-2.5mu$, with the linear read-out trained on $k$ labelled training videos (patients); fitted per draw, mean\,$\pm$\,std over 5 draws shared by the versions (\emph{all}: all training videos, 5 read-out initialisations).
  Bottom row: GynSurg, with its action accuracy and its two event metrics.
  Data: \cref{tab:fewver,tab:fewverb}.}
  \label{fig:wfew}
\end{figure*}

\Cref{fig:wfew} fits each encoder separately and each $k$ alone: the slope of the score against $W$ across the versions of an encoder.
\cref{tab:fewver,tab:fewverb} give the scores of every version of each encoder for each $k$, the data that \cref{fig:wfew} fits.
\cref{tab:fewmean} gives the mean over all 11 official metrics with few labels.

\begin{table*}[t]
\centering
\caption{\textbf{Few labelled patients: the data behind \cref{fig:wfew}, SurgeNetXL encoders.}
Row $W\mkern-2.5mu$: the $W$ of the metric's benchmark for every version (the two GynSurg event metrics use the GynSurg $W\mkern-2.5mu$).
Other rows: the metric with the linear read-out trained on $k$ labelled training videos (patients) or on all.
\emph{start} (grey): score of the starting encoder; other columns: version minus starting encoder on the same $k$ videos in each draw; mean\,$\pm$\,std over 5 draws (\emph{all}: 5 read-out initialisations).
50\%, 100\%: \method{} with that share of same-video pairs; rand.: random cross-patient pairs; capt.: caption-neighbour pairs; align.: video--text alignment.
\textbf{Bold}: the highest version of an encoder in a row, when it is above the starting encoder.}
\label{tab:fewver}
\setlength{\tabcolsep}{2.5pt}
\resizebox{\linewidth}{!}{%
\begin{tabular}{lccccccccccccccc}
\toprule
& & \multicolumn{7}{c}{SurgeNetXL-DINOv2} & \multicolumn{7}{c}{SurgeNetXL-DINOv3} \\
\cmidrule(lr){3-9} \cmidrule(lr){10-16}
Metric & $k$ & start & \method & 50\% & 100\% & rand. & capt. & align. & start & \method & 50\% & 100\% & rand. & capt. & align. \\
\midrule
\multirow{6}{*}{CholecT50 IVT} & $W$ & \textit{0.06} & \textit{0.40} & \textit{0.20} & \textit{0.10} & \textit{0.22} & \textit{0.29} & \textit{0.22} & \textit{0.54} & \textit{0.64} & \textit{0.41} & \textit{0.27} & \textit{0.57} & \textit{0.58} & \textit{0.55} \\
 & 1 & \textcolor{gray}{10.3\std{1.8}} & \textbf{+2.3\std{0.9}} & +1.2\std{1.0} & $-$3.1\std{1.8} & +0.8\std{1.0} & +1.7\std{0.7} & +1.8\std{1.8} & \textcolor{gray}{12.4\std{1.4}} & +0.3\std{0.2} & +0.1\std{1.2} & $-$1.8\std{1.1} & 0.0\std{0.8} & +0.1\std{0.2} & \textbf{+1.1\std{0.5}} \\
 & 2 & \textcolor{gray}{12.8\std{0.6}} & \textbf{+2.1\std{0.8}} & +1.1\std{0.8} & $-$3.9\std{0.6} & +0.5\std{0.4} & +1.9\std{0.8} & +1.8\std{1.0} & \textcolor{gray}{14.7\std{0.8}} & +0.8\std{0.6} & +0.1\std{1.0} & $-$1.6\std{1.1} & $-$0.1\std{0.9} & +0.7\std{1.3} & \textbf{+1.0\std{1.4}} \\
 & 4 & \textcolor{gray}{15.3\std{0.8}} & \textbf{+2.1\std{0.9}} & +1.4\std{1.2} & $-$5.4\std{0.6} & $-$0.6\std{0.5} & +1.7\std{0.8} & +1.6\std{1.0} & \textcolor{gray}{16.6\std{1.7}} & +0.9\std{0.8} & +1.1\std{1.1} & $-$1.9\std{0.6} & $-$0.3\std{1.3} & +1.2\std{1.1} & \textbf{+1.7\std{0.7}} \\
 & 8 & \textcolor{gray}{17.6\std{0.9}} & \textbf{+2.8\std{0.8}} & +2.1\std{0.8} & $-$5.8\std{0.6} & $-$0.4\std{0.5} & +2.1\std{0.9} & +2.1\std{0.8} & \textcolor{gray}{19.5\std{1.1}} & +1.1\std{0.4} & +1.6\std{0.5} & $-$1.1\std{1.0} & $-$0.2\std{0.9} & +0.8\std{0.5} & \textbf{+1.8\std{1.0}} \\
 & all & \textcolor{gray}{23.5\std{0.0}} & +1.6\std{0.0} & +1.8\std{0.0} & $-$7.5\std{0.0} & $-$0.1\std{0.0} & \textbf{+1.9\std{0.0}} & +0.9\std{0.0} & \textcolor{gray}{25.0\std{0.0}} & +0.8\std{0.0} & +2.1\std{0.0} & $-$1.4\std{0.0} & +0.2\std{0.0} & $-$0.2\std{0.0} & \textbf{+2.3\std{0.0}} \\
\midrule
\multirow{6}{*}{SAR-RARP50 score} & $W$ & \textit{0.07} & \textit{0.17} & \textit{0.11} & \textit{0.15} & \textit{0.13} & \textit{0.16} & \textit{0.13} & \textit{0.24} & \textit{0.30} & \textit{0.17} & \textit{0.16} & \textit{0.24} & \textit{0.31} & \textit{0.27} \\
 & 1 & \textcolor{gray}{25.2\std{4.0}} & \textbf{+1.3\std{3.4}} & $-$2.0\std{2.4} & $-$9.1\std{2.6} & $-$2.4\std{2.7} & +0.3\std{3.8} & $-$1.2\std{2.3} & \textcolor{gray}{28.2\std{6.2}} & \textbf{+3.0\std{5.7}} & $-$2.5\std{5.1} & $-$4.9\std{4.4} & +0.3\std{3.1} & \textbf{+3.0\std{4.6}} & $-$1.2\std{2.5} \\
 & 2 & \textcolor{gray}{29.2\std{3.2}} & +0.1\std{1.8} & $-$4.8\std{4.0} & $-$5.8\std{6.7} & \textbf{+4.0\std{1.9}} & $-$1.2\std{0.7} & $-$1.8\std{3.0} & \textcolor{gray}{32.8\std{0.5}} & \textbf{+1.5\std{2.9}} & $-$2.8\std{1.2} & $-$3.5\std{5.3} & +1.0\std{3.0} & +0.3\std{2.2} & $-$1.7\std{1.4} \\
 & 4 & \textcolor{gray}{31.8\std{2.8}} & +2.8\std{3.6} & +2.0\std{3.7} & $-$5.0\std{3.7} & +2.7\std{4.0} & \textbf{+4.0\std{5.6}} & +2.4\std{6.1} & \textcolor{gray}{32.6\std{2.1}} & +2.8\std{2.9} & +2.1\std{2.0} & $-$3.8\std{5.7} & \textbf{+4.5\std{2.7}} & +3.0\std{1.9} & +2.3\std{4.0} \\
 & 8 & \textcolor{gray}{35.2\std{3.7}} & +6.9\std{2.4} & +1.0\std{1.6} & $-$3.0\std{3.8} & +3.6\std{3.8} & \textbf{+7.5\std{2.9}} & +3.5\std{5.1} & \textcolor{gray}{38.8\std{2.5}} & \textbf{+2.7\std{1.8}} & $-$0.2\std{2.1} & $-$1.4\std{1.7} & +2.0\std{3.6} & +0.7\std{1.7} & 0.0\std{1.7} \\
 & all & \textcolor{gray}{49.2\std{0.0}} & 0.0\std{0.0} & $-$0.2\std{0.0} & $-$3.1\std{0.0} & $-$0.7\std{0.0} & \textbf{+0.1\std{0.1}} & $-$0.4\std{0.0} & \textcolor{gray}{46.5\std{0.0}} & +2.7\std{0.0} & \textbf{+2.8\std{0.1}} & $-$0.8\std{0.1} & +2.5\std{0.1} & $-$1.6\std{0.0} & $-$1.9\std{0.0} \\
\midrule
\multirow{6}{*}{MultiBypass140 step F1} & $W$ & \textit{0.10} & \textit{0.50} & \textit{0.14} & \textit{0.03} & \textit{0.26} & \textit{0.38} & \textit{0.30} & \textit{0.57} & \textit{0.78} & \textit{0.52} & \textit{0.39} & \textit{0.61} & \textit{0.76} & \textit{0.72} \\
 & 1 & \textcolor{gray}{5.5\std{2.6}} & \textbf{+14.6\std{4.2}} & +4.1\std{1.2} & $-$2.8\std{1.8} & +4.1\std{0.7} & +10.3\std{2.9} & +7.0\std{2.8} & \textcolor{gray}{19.6\std{6.2}} & +5.8\std{1.0} & +1.6\std{1.2} & $-$1.7\std{1.8} & +0.7\std{1.5} & \textbf{+6.1\std{1.3}} & +4.0\std{1.0} \\
 & 2 & \textcolor{gray}{23.4\std{5.0}} & \textbf{+11.0\std{1.3}} & +4.0\std{1.0} & $-$11.6\std{1.8} & +3.0\std{0.6} & +9.6\std{1.0} & +7.4\std{1.0} & \textcolor{gray}{31.0\std{7.0}} & +4.3\std{2.0} & +2.3\std{1.3} & $-$2.1\std{0.6} & +0.1\std{0.6} & \textbf{+4.9\std{2.6}} & +3.5\std{1.1} \\
 & 4 & \textcolor{gray}{35.3\std{1.1}} & \textbf{+8.2\std{0.8}} & +3.2\std{0.3} & $-$13.1\std{1.2} & +1.3\std{0.7} & +6.9\std{0.6} & +5.9\std{1.0} & \textcolor{gray}{42.5\std{1.3}} & +2.3\std{0.6} & \textbf{+3.1\std{0.8}} & $-$0.7\std{0.4} & $-$0.4\std{0.5} & +2.0\std{0.7} & +2.1\std{0.5} \\
 & 8 & \textcolor{gray}{40.0\std{1.4}} & \textbf{+6.6\std{1.3}} & +2.2\std{0.7} & $-$12.9\std{0.7} & +0.2\std{0.7} & +5.3\std{0.8} & +4.5\std{0.8} & \textcolor{gray}{46.1\std{1.0}} & +1.6\std{0.3} & \textbf{+2.0\std{0.3}} & $-$0.4\std{0.4} & $-$0.7\std{0.3} & +1.2\std{0.2} & +1.8\std{0.3} \\
 & all & \textcolor{gray}{52.7\std{0.0}} & \textbf{+2.4\std{0.0}} & +1.1\std{0.0} & $-$9.5\std{0.0} & $-$2.4\std{0.5} & +1.9\std{0.0} & +1.5\std{0.0} & \textcolor{gray}{52.5\std{0.0}} & +0.8\std{0.0} & \textbf{+2.5\std{0.0}} & +1.1\std{0.0} & $-$1.1\std{0.0} & +0.6\std{0.0} & +0.7\std{0.0} \\
\midrule
\multirow{6}{*}{GynSurg action acc.} & $W$ & \textit{0.15} & \textit{0.42} & \textit{0.20} & \textit{0.10} & \textit{0.23} & \textit{0.48} & \textit{0.33} & \textit{0.26} & \textit{0.54} & \textit{0.16} & \textit{0.11} & \textit{0.23} & \textit{0.43} & \textit{0.31} \\
 & 1 & \textcolor{gray}{20.4\std{0.4}} & +0.5\std{0.7} & \textbf{+1.0\std{1.5}} & +0.5\std{2.7} & $-$0.4\std{0.5} & +0.9\std{1.3} & +0.5\std{0.9} & \textcolor{gray}{20.8\std{1.3}} & +1.3\std{0.8} & $-$0.2\std{0.5} & $-$0.5\std{2.5} & +0.2\std{0.3} & +0.7\std{0.8} & \textbf{+1.9\std{1.7}} \\
 & 2 & \textcolor{gray}{30.6\std{3.8}} & +3.4\std{2.4} & $-$0.7\std{2.2} & $-$6.0\std{2.5} & $-$1.7\std{2.3} & \textbf{+5.8\std{1.9}} & +2.3\std{2.2} & \textcolor{gray}{31.7\std{5.1}} & \textbf{+7.3\std{2.6}} & $-$2.9\std{2.7} & $-$6.1\std{3.3} & $-$1.3\std{1.6} & +5.9\std{2.4} & +3.1\std{2.4} \\
 & 4 & \textcolor{gray}{33.0\std{2.8}} & +1.6\std{3.8} & +0.8\std{1.8} & $-$6.4\std{2.8} & $-$2.8\std{2.8} & \textbf{+4.3\std{2.9}} & +2.7\std{1.5} & \textcolor{gray}{36.8\std{2.7}} & \textbf{+3.7\std{1.7}} & $-$4.4\std{1.8} & $-$8.2\std{2.7} & $-$4.1\std{2.6} & +1.2\std{2.0} & +1.0\std{1.1} \\
 & 8 & \textcolor{gray}{42.3\std{4.6}} & +2.4\std{1.1} & $-$0.2\std{1.7} & $-$9.2\std{3.7} & $-$4.0\std{1.1} & \textbf{+3.4\std{2.2}} & +1.6\std{2.1} & \textcolor{gray}{41.8\std{5.5}} & \textbf{+4.8\std{2.3}} & $-$2.2\std{3.4} & $-$6.3\std{3.9} & $-$3.6\std{3.3} & +3.2\std{3.0} & +3.5\std{2.2} \\
 & all & \textcolor{gray}{62.7\std{0.0}} & $-$2.0\std{0.1} & $-$1.3\std{0.0} & $-$6.2\std{0.0} & $-$5.7\std{0.2} & \textbf{+2.3\std{0.0}} & +0.4\std{0.0} & \textcolor{gray}{57.3\std{0.1}} & \textbf{+4.9\std{0.1}} & +2.9\std{0.7} & +0.4\std{0.5} & $-$0.5\std{0.1} & +2.9\std{0.1} & +2.9\std{0.1} \\
\midrule
\multirow{6}{*}{GynSurg bleeding F1} & $W$ & \textit{0.15} & \textit{0.42} & \textit{0.20} & \textit{0.10} & \textit{0.23} & \textit{0.48} & \textit{0.33} & \textit{0.26} & \textit{0.54} & \textit{0.16} & \textit{0.11} & \textit{0.23} & \textit{0.43} & \textit{0.31} \\
 & 1 & \textcolor{gray}{12.1\std{6.6}} & +11.5\std{9.5} & +16.6\std{6.4} & +14.6\std{4.9} & $-$0.1\std{6.4} & \textbf{+16.7\std{13.9}} & +10.6\std{5.2} & \textcolor{gray}{15.2\std{9.2}} & +6.4\std{10.3} & \textbf{+10.8\std{9.5}} & +2.7\std{9.1} & $-$1.1\std{4.4} & +9.3\std{11.3} & +6.8\std{8.6} \\
 & 2 & \textcolor{gray}{26.5\std{13.9}} & +6.4\std{6.7} & +7.0\std{7.0} & +6.2\std{4.9} & $-$2.5\std{5.4} & \textbf{+12.7\std{4.8}} & +4.8\std{5.1} & \textcolor{gray}{26.7\std{9.5}} & +2.3\std{4.2} & 0.0\std{8.6} & +2.0\std{3.7} & +4.5\std{6.2} & +5.3\std{3.3} & \textbf{+8.1\std{6.8}} \\
 & 4 & \textcolor{gray}{40.5\std{7.9}} & +4.4\std{2.0} & +6.0\std{4.2} & +3.6\std{9.9} & $-$7.5\std{6.2} & \textbf{+7.8\std{4.9}} & $-$1.2\std{6.7} & \textcolor{gray}{39.0\std{6.4}} & $-$3.2\std{3.5} & $-$2.2\std{6.2} & \textbf{+5.2\std{9.0}} & +0.5\std{5.4} & $-$2.9\std{3.3} & $-$0.7\std{2.6} \\
 & 8 & \textcolor{gray}{43.2\std{9.5}} & +7.4\std{3.8} & +1.1\std{3.9} & $-$5.1\std{3.2} & $-$6.0\std{6.0} & \textbf{+11.7\std{6.4}} & +6.3\std{5.8} & \textcolor{gray}{45.5\std{6.3}} & +0.4\std{2.4} & $-$6.3\std{3.9} & $-$9.6\std{5.7} & \textbf{+1.8\std{3.8}} & $-$3.8\std{2.9} & +0.8\std{2.7} \\
 & all & \textcolor{gray}{53.8\std{0.0}} & +4.9\std{0.0} & +7.4\std{0.0} & $-$0.3\std{0.0} & $-$3.5\std{0.0} & \textbf{+9.4\std{0.0}} & +8.6\std{0.0} & \textcolor{gray}{49.3\std{0.0}} & \textbf{+6.7\std{0.0}} & +5.9\std{0.0} & +2.3\std{0.0} & $-$0.5\std{0.0} & +2.8\std{0.0} & +6.6\std{0.0} \\
\midrule
\multirow{6}{*}{GynSurg smoke F1} & $W$ & \textit{0.15} & \textit{0.42} & \textit{0.20} & \textit{0.10} & \textit{0.23} & \textit{0.48} & \textit{0.33} & \textit{0.26} & \textit{0.54} & \textit{0.16} & \textit{0.11} & \textit{0.23} & \textit{0.43} & \textit{0.31} \\
 & 1 & \textcolor{gray}{21.7\std{14.0}} & +1.3\std{5.8} & +3.1\std{4.0} & \textbf{+6.4\std{8.5}} & $-$0.1\std{7.3} & +4.0\std{8.4} & +0.8\std{8.8} & \textcolor{gray}{19.7\std{5.5}} & +3.2\std{6.1} & +2.4\std{4.0} & $-$1.4\std{7.9} & +2.6\std{4.5} & \textbf{+5.3\std{3.2}} & +0.9\std{4.6} \\
 & 2 & \textcolor{gray}{28.6\std{11.7}} & +10.9\std{9.1} & +6.5\std{6.1} & $-$1.0\std{12.8} & +7.9\std{11.6} & \textbf{+11.9\std{10.2}} & +8.0\std{6.8} & \textcolor{gray}{32.3\std{12.8}} & \textbf{+11.2\std{4.0}} & $-$1.1\std{7.4} & $-$7.2\std{11.0} & +1.9\std{4.9} & +8.1\std{5.9} & +2.7\std{1.8} \\
 & 4 & \textcolor{gray}{49.7\std{9.9}} & \textbf{+7.8\std{6.5}} & +5.5\std{7.7} & $-$2.0\std{1.1} & +5.5\std{5.5} & +7.3\std{7.9} & +5.6\std{7.1} & \textcolor{gray}{53.1\std{4.3}} & +4.1\std{1.9} & +2.1\std{5.6} & $-$4.6\std{7.5} & +1.0\std{3.0} & \textbf{+6.5\std{3.3}} & +0.9\std{3.5} \\
 & 8 & \textcolor{gray}{62.0\std{4.2}} & +1.1\std{3.7} & $-$4.0\std{2.2} & $-$7.6\std{2.1} & +1.5\std{1.8} & \textbf{+3.0\std{2.6}} & $-$1.3\std{1.9} & \textcolor{gray}{61.9\std{2.9}} & +2.9\std{1.4} & \textbf{+3.5\std{4.1}} & $-$4.2\std{0.6} & +1.0\std{3.7} & +3.3\std{2.0} & \textbf{+3.5\std{2.4}} \\
 & all & \textcolor{gray}{70.4\std{0.0}} & $-$1.8\std{0.0} & $-$1.5\std{0.0} & $-$12.0\std{0.0} & $-$2.9\std{0.0} & $-$1.9\std{0.0} & $-$4.2\std{0.0} & \textcolor{gray}{67.5\std{0.0}} & +2.3\std{0.0} & \textbf{+7.0\std{0.0}} & $-$0.7\std{0.0} & +1.0\std{0.0} & +0.9\std{0.0} & $-$0.7\std{0.0} \\
\bottomrule
\end{tabular}}
\end{table*}

\begin{table*}[t]
\centering
\caption{\textbf{Few labelled patients: OmniRAS.}
As \cref{tab:fewver}.}
\label{tab:fewverb}
\setlength{\tabcolsep}{2.5pt}
\resizebox{0.55\linewidth}{!}{%
\begin{tabular}{lcccccccc}
\toprule
& & \multicolumn{7}{c}{OmniRAS} \\
\cmidrule(lr){3-9}
Metric & $k$ & start & \method & 50\% & 100\% & rand. & capt. & align. \\
\midrule
\multirow{6}{*}{CholecT50 IVT} & $W$ & \textit{0.41} & \textit{0.60} & \textit{0.37} & \textit{0.13} & \textit{0.37} & \textit{0.54} & \textit{0.54} \\
 & 1 & \textcolor{gray}{7.6\std{0.6}} & +3.1\std{1.0} & +1.2\std{0.9} & $-$1.6\std{0.6} & $-$0.5\std{0.5} & +2.1\std{0.9} & \textbf{+3.7\std{1.2}} \\
 & 2 & \textcolor{gray}{9.2\std{0.7}} & +3.5\std{0.3} & +0.7\std{0.2} & $-$2.3\std{0.4} & $-$0.4\std{0.1} & +2.1\std{0.5} & \textbf{+3.7\std{0.3}} \\
 & 4 & \textcolor{gray}{10.9\std{0.4}} & +3.8\std{0.7} & +0.7\std{0.2} & $-$2.1\std{1.1} & $-$1.3\std{0.1} & +2.6\std{0.4} & \textbf{+3.9\std{1.0}} \\
 & 8 & \textcolor{gray}{13.4\std{0.5}} & \textbf{+4.7\std{0.5}} & +0.9\std{0.7} & $-$2.8\std{0.4} & $-$1.8\std{0.5} & +2.3\std{0.5} & +4.6\std{1.0} \\
 & all & \textcolor{gray}{19.3\std{0.0}} & \textbf{+4.9\std{0.0}} & $-$0.4\std{0.0} & $-$4.1\std{0.0} & $-$0.9\std{0.0} & +1.6\std{0.0} & \textbf{+4.9\std{0.0}} \\
\midrule
\multirow{6}{*}{SAR-RARP50 score} & $W$ & \textit{0.36} & \textit{0.41} & \textit{0.33} & \textit{0.23} & \textit{0.35} & \textit{0.44} & \textit{0.32} \\
 & 1 & \textcolor{gray}{35.6\std{3.6}} & $-$0.6\std{1.2} & $-$6.9\std{3.3} & $-$13.5\std{5.3} & $-$1.7\std{3.0} & $-$2.6\std{3.4} & $-$2.7\std{1.6} \\
 & 2 & \textcolor{gray}{36.6\std{5.3}} & $-$0.3\std{5.1} & $-$5.3\std{6.1} & $-$11.6\std{7.1} & $-$3.3\std{3.7} & $-$1.4\std{4.7} & $-$3.7\std{5.8} \\
 & 4 & \textcolor{gray}{41.5\std{3.6}} & \textbf{+3.4\std{3.9}} & $-$1.5\std{3.6} & $-$8.0\std{3.9} & $-$1.2\std{3.2} & $-$0.8\std{3.0} & $-$1.5\std{4.0} \\
 & 8 & \textcolor{gray}{50.2\std{2.3}} & $-$0.9\std{2.3} & $-$4.3\std{2.5} & $-$9.6\std{1.1} & $-$3.5\std{2.4} & $-$4.5\std{2.1} & $-$6.6\std{2.5} \\
 & all & \textcolor{gray}{57.3\std{0.1}} & \textbf{+0.8\std{0.1}} & $-$2.6\std{0.1} & $-$8.5\std{0.0} & $-$0.5\std{0.1} & $-$2.7\std{0.1} & $-$4.9\std{0.1} \\
\midrule
\multirow{6}{*}{MultiBypass140 step F1} & $W$ & \textit{0.30} & \textit{0.74} & \textit{0.42} & \textit{0.11} & \textit{0.36} & \textit{0.75} & \textit{0.63} \\
 & 1 & \textcolor{gray}{8.6\std{2.8}} & +9.0\std{1.9} & +1.0\std{1.7} & $-$5.3\std{2.2} & 0.0\std{0.6} & \textbf{+9.5\std{2.5}} & +9.4\std{2.9} \\
 & 2 & \textcolor{gray}{13.6\std{2.4}} & +11.6\std{1.1} & +3.0\std{1.1} & $-$6.8\std{1.8} & +0.2\std{0.9} & +12.0\std{1.8} & \textbf{+13.1\std{1.4}} \\
 & 4 & \textcolor{gray}{21.8\std{0.9}} & +9.2\std{0.9} & +4.7\std{0.7} & $-$8.5\std{1.1} & $-$1.6\std{0.6} & +9.9\std{0.7} & \textbf{+11.7\std{1.0}} \\
 & 8 & \textcolor{gray}{26.6\std{0.7}} & +8.4\std{0.7} & +4.3\std{1.0} & $-$8.2\std{0.9} & $-$1.6\std{0.6} & +8.9\std{0.9} & \textbf{+10.4\std{1.0}} \\
 & all & \textcolor{gray}{41.8\std{0.0}} & +4.4\std{0.1} & +3.7\std{0.1} & $-$4.6\std{0.1} & $-$2.0\std{0.1} & +4.9\std{0.1} & \textbf{+5.2\std{0.0}} \\
\midrule
\multirow{6}{*}{GynSurg action acc.} & $W$ & \textit{0.43} & \textit{0.67} & \textit{0.35} & \textit{0.12} & \textit{0.42} & \textit{0.62} & \textit{0.61} \\
 & 1 & \textcolor{gray}{22.4\std{3.0}} & \textbf{+4.8\std{2.7}} & +0.4\std{0.5} & $-$2.2\std{2.0} & +0.1\std{1.0} & +3.3\std{2.3} & +1.8\std{2.0} \\
 & 2 & \textcolor{gray}{34.8\std{5.7}} & \textbf{+7.7\std{1.8}} & $-$0.5\std{2.0} & $-$8.8\std{3.7} & $-$1.4\std{1.2} & +5.3\std{2.3} & +4.7\std{1.7} \\
 & 4 & \textcolor{gray}{38.2\std{1.8}} & \textbf{+8.8\std{2.4}} & +1.2\std{2.4} & $-$10.9\std{1.7} & $-$3.4\std{1.6} & +7.6\std{3.1} & +3.3\std{3.1} \\
 & 8 & \textcolor{gray}{45.5\std{4.3}} & \textbf{+6.3\std{3.1}} & +0.1\std{2.3} & $-$8.3\std{2.1} & $-$3.9\std{1.3} & +3.0\std{1.4} & +5.4\std{2.2} \\
 & all & \textcolor{gray}{66.7\std{0.0}} & \textbf{+1.8\std{0.1}} & $-$3.4\std{0.1} & $-$8.2\std{0.0} & $-$3.9\std{0.0} & $-$1.2\std{0.0} & +1.0\std{0.0} \\
\midrule
\multirow{6}{*}{GynSurg bleeding F1} & $W$ & \textit{0.43} & \textit{0.67} & \textit{0.35} & \textit{0.12} & \textit{0.42} & \textit{0.62} & \textit{0.61} \\
 & 1 & \textcolor{gray}{31.5\std{8.6}} & \textbf{+15.3\std{5.8}} & +2.4\std{6.7} & $-$17.4\std{4.0} & $-$6.9\std{5.6} & +4.4\std{10.5} & +10.4\std{2.9} \\
 & 2 & \textcolor{gray}{33.6\std{8.4}} & \textbf{+6.1\std{5.2}} & +3.7\std{4.8} & $-$3.1\std{2.8} & $-$2.7\std{2.4} & +4.3\std{5.1} & +5.6\std{7.2} \\
 & 4 & \textcolor{gray}{39.8\std{8.0}} & +8.2\std{3.5} & +5.6\std{5.8} & $-$1.2\std{5.4} & $-$2.5\std{4.6} & +3.0\std{3.7} & \textbf{+13.6\std{3.8}} \\
 & 8 & \textcolor{gray}{49.5\std{6.0}} & +9.7\std{6.5} & +6.6\std{4.5} & $-$6.8\std{3.9} & $-$3.7\std{2.7} & +9.0\std{7.0} & \textbf{+10.0\std{4.5}} \\
 & all & \textcolor{gray}{58.3\std{0.0}} & \textbf{+10.0\std{0.0}} & +5.5\std{0.0} & $-$10.7\std{0.0} & $-$6.5\std{0.0} & +9.4\std{0.0} & +6.8\std{0.0} \\
\midrule
\multirow{6}{*}{GynSurg smoke F1} & $W$ & \textit{0.43} & \textit{0.67} & \textit{0.35} & \textit{0.12} & \textit{0.42} & \textit{0.62} & \textit{0.61} \\
 & 1 & \textcolor{gray}{43.4\std{8.9}} & \textbf{+1.2\std{5.3}} & $-$13.4\std{5.6} & $-$22.2\std{16.0} & $-$7.6\std{7.3} & $-$6.2\std{11.2} & $-$10.0\std{13.4} \\
 & 2 & \textcolor{gray}{53.7\std{10.8}} & +0.1\std{3.4} & $-$7.9\std{6.1} & $-$11.1\std{5.2} & $-$3.2\std{3.2} & \textbf{+2.2\std{5.3}} & $-$7.6\std{5.7} \\
 & 4 & \textcolor{gray}{69.6\std{2.8}} & \textbf{+1.5\std{2.5}} & $-$4.7\std{1.9} & $-$13.9\std{2.8} & $-$3.1\std{3.6} & $-$0.3\std{3.4} & $-$4.8\std{3.6} \\
 & 8 & \textcolor{gray}{73.7\std{1.7}} & $-$1.2\std{2.7} & $-$4.3\std{1.6} & $-$8.6\std{2.6} & $-$1.3\std{0.7} & $-$1.2\std{1.7} & $-$1.8\std{1.6} \\
 & all & \textcolor{gray}{79.3\std{0.0}} & $-$1.2\std{0.0} & $-$2.8\std{0.0} & $-$4.7\std{0.0} & $-$1.3\std{0.0} & $-$2.7\std{0.3} & $-$2.3\std{0.0} \\
\bottomrule
\end{tabular}}
\end{table*}

\ifarxiv
\Cref{fig:wscatteravg} shows the points of \cref{fig:wscatter} with the score averaged over $k = 1, 2, 4, 8$.
\method has a higher few-label score than alignment in 13 of the 18 encoder--metric pairs (three encoders $\times$ six metrics) and is above its starting encoder in all 18 (alignment: 15).
\Cref{tab:alignfew} gives the difference between \method and alignment averaged over $k$.

\begin{figure*}[t]
  \centering
  \includegraphics[width=\textwidth]{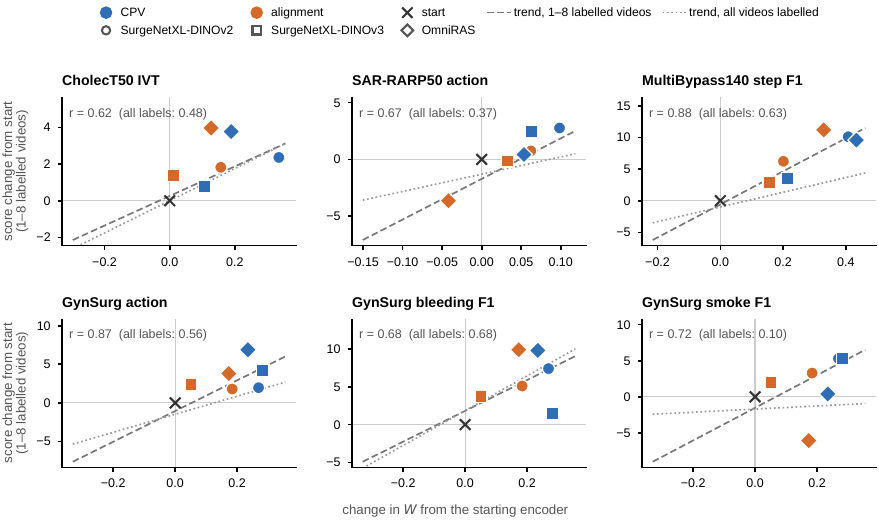}
  \vspace{-1.5em}
  \caption{\textbf{Change in score against change in $W\mkern-2.5mu$, averaged over one to eight labelled training videos.}
  As \cref{fig:wscatter}, with the score averaged over $k = 1, 2, 4, 8$.
  $\times$: starting encoder; blue: \method; orange: video--text alignment; dashed: least-squares line through all trained versions of the three encoders, of which only \method and alignment are drawn ($r$: Pearson correlation); dotted: the same fit with all training videos labelled ($r$ in brackets).}
  \label{fig:wscatteravg}
\end{figure*}
\fi

\begin{table}[t]
  \centering
  \caption{\textbf{\method vs.\ video--text alignment with few labelled patients.}
  \method minus alignment from the same starting encoder (columns), in points of the main official test metric of each benchmark and of the two GynSurg event metrics (indented), with the linear read-out trained on $k = 1, 2, 4, 8$ labelled training videos (both on the same videos in each draw), averaged over $k$; mean\,$\pm$\,std over 5 draws.
  For single $k$, \method is higher in 50 of the 72 comparisons (three encoders $\times$ six metrics $\times$ four $k$; sign test, $p = 0.001$).
  \textbf{Bold}: mean $> 0$ and std $<$ mean; \textcolor{gray}{grey}: otherwise.}
  \label{tab:alignfew}
  \setlength{\tabcolsep}{3pt}
  \resizebox{\linewidth}{!}{%
  \begin{tabular}{lccc}
    \toprule
    Metric & \shortstack{SurgeNetXL\\DINOv2} & \shortstack{SurgeNetXL\\DINOv3} & OmniRAS \\
    \midrule
CholecT50 IVT & \textcolor{gray}{+0.5\std{0.6}} & \textcolor{gray}{$-$0.6\std{0.4}} & \textcolor{gray}{$-$0.2\std{0.2}} \\
SAR-RARP50 score & \textcolor{gray}{+2.0\std{2.3}} & \textbf{+2.6\std{1.6}} & \textbf{+4.1\std{0.5}} \\
MultiBypass140 step F1 & \textbf{+3.9\std{0.5}} & \textbf{+0.7\std{0.3}} & \textcolor{gray}{$-$1.6\std{0.4}} \\
GynSurg action acc. & \textcolor{gray}{+0.2\std{0.9}} & \textbf{+1.9\std{0.6}} & \textbf{+3.1\std{0.2}} \\
\quad bleeding F1 & \textbf{+2.3\std{1.6}} & \textcolor{gray}{$-$2.3\std{1.6}} & \textcolor{gray}{$-$0.1\std{2.0}} \\
\quad smoke F1 & \textbf{+2.0\std{0.9}} & \textbf{+3.4\std{1.9}} & \textbf{+6.5\std{3.3}} \\
    \bottomrule
  \end{tabular}}
\end{table}

\begin{table*}[t]
  \centering
  \caption{\textbf{Few labelled patients: mean over the 11 official metrics.}
  Difference between two versions of an encoder, in points, with the linear read-out trained on $k = 1, 2, 4, 8$ labelled training videos (the same videos for all versions in each draw), averaged over the 11 official metrics of \cref{tab:mainfull} and the four $k$; mean\,$\pm$\,std over 5 draws.
  Won: cells with the higher score (11 metrics $\times$ four $k$ per encoder); $p$: two-sided sign test over the cells, ties (difference below 0.05) split evenly, as everywhere in the paper.
  The six metrics of \cref{fig:wscatter} are among the 11.
  \textbf{Bold}: mean $>$ std.}
  \label{tab:fewmean}
  \setlength{\tabcolsep}{3pt}
  \resizebox{0.8\textwidth}{!}{%
  \begin{tabular}{lccccccccc}
    \toprule
    & \multicolumn{3}{c}{\method $-$ start} & \multicolumn{3}{c}{alignment $-$ start} & \multicolumn{3}{c}{\method $-$ alignment} \\
    \cmidrule(lr){2-4} \cmidrule(lr){5-7} \cmidrule(lr){8-10}
    Encoder & mean & won & $p$ & mean & won & $p$ & mean & won & $p$ \\
    \midrule
SurgeNetXL-DINOv2 & \textbf{+6.5\std{0.7}} & 44 of 44 & $<10^{-12}$ & \textbf{+3.8\std{1.1}} & 38 of 44 & $<10^{-6}$ & \textbf{+2.6\std{0.6}} & 42 of 44 & $<10^{-10}$ \\
SurgeNetXL-DINOv3 & \textbf{+2.5\std{0.5}} & 43 of 44 & $<10^{-11}$ & \textbf{+1.6\std{0.3}} & 34 of 44 & 0.0001 & \textbf{+0.9\std{0.3}} & 26 of 44 & 0.22 \\
OmniRAS & \textbf{+7.1\std{0.4}} & 40 of 44 & $<10^{-7}$ & \textbf{+5.7\std{0.5}} & 36 of 44 & $<10^{-4}$ & \textbf{+1.3\std{0.4}} & 27 of 44 & 0.17 \\
\midrule
All three & \textbf{+5.3\std{0.5}} & 127 of 132 & $<10^{-30}$ & \textbf{+3.7\std{0.6}} & 108 of 132 & $<10^{-13}$ & \textbf{+1.6\std{0.3}} & 95 of 132 & $<10^{-6}$ \\
    \bottomrule
  \end{tabular}}
\end{table*}

\paragraph{Further few-label results.}
Averaged over $k$ \ifarxiv(\cref{fig:wscatteravg})\fi, the correlation between the change in $W$ and the change in score is $r = 0.62$ to 0.88 on the six metrics, against 0.10 to 0.68 with all labels.
Per $+0.1$ of $W\mkern-2.5mu$, MultiBypass140 step F1 gains 2.6 points with few labels and 1.2 with all, GynSurg action accuracy 2.0 and 1.2, and GynSurg smoke F1 2.3 and 0.2; for smoke F1 the all-label line is nearly flat ($r = 0.10$).
Among the other versions, caption-neighbour pairs are above the starting encoder in 62 of the 72 few-label cells (three encoders $\times$ six metrics $\times$ four $k$), alignment in 56, 50\% same-video pairs in 47, random pairs in 28 and 100\% same-video pairs in 8 (\cref{tab:fewver,tab:fewverb}).
For SurgeNetXL-DINOv2 and SurgeNetXL-DINOv3, with seven versions each, the per-encoder slope of \cref{fig:wfew} is positive in 44 of the 48 fits with $k \leq 8$ (two encoders, six metrics, four $k$), in 32 of them in each of the five draws, and it is steeper than with all labels on four metrics (MultiBypass140 step F1 in 8 of 8 fits, SAR-RARP50 and GynSurg smoke F1 in 7, and GynSurg action accuracy in 6); for OmniRAS, also with seven versions, it is positive in all 24 fits.
On the two SurgeNetXL encoders, all 32 mean gains with $k \leq 8$ are positive and 23 are positive in each of the five draws (up to $+14.6$ MultiBypass140 step F1 with one video on SurgeNetXL-DINOv2); on OmniRAS, the gains on CholecT50, MultiBypass140 and GynSurg are positive in every draw for every $k$, whereas on SAR-RARP50 the mean gain is negative for three of the four $k$ (\cref{tab:fewverb}).
\method is the highest version of its encoder in 27 of the 72 rows of \cref{tab:fewver,tab:fewverb} (one row per encoder, metric and $k$), caption-neighbour pairs in 18 and alignment in 14; in 4 rows, all from OmniRAS, no version is above the starting encoder.
The two event metrics of GynSurg are noisier across draws (std of the per-encoder slope up to 4.0 points for smoke F1 and 3.1 for bleeding F1).
A test fixed in advance gives the same picture across ten encoders of our experiments: the three starting encoders and seven versions trained from them (\method from each, alignment from the two SurgeNetXL encoders, and 50\% and 100\% same-video pairs from SurgeNetXL-DINOv3).
Within a benchmark, the rank of $W$ correlates with retention, the main metric with one labelled video divided by the same metric with all ($r = 0.54$ over 40 encoder--benchmark pairs; $p = 0.0003$, two-sided test of zero correlation).
The relation is strong on MultiBypass140 (Spearman 0.93) and SAR-RARP50 (0.82) and weak on GynSurg (0.35) and CholecT50 (0.07).
With all labels, the caption-neighbour pairs of SurgeNetXL-DINOv2 are above \method on 7 of the 11 official metrics (GynSurg action 65.0 vs.\ 60.7 and bleeding F1 63.3 vs.\ 58.8) and below it on instruments (77.0 vs.\ 82.7) and verbs (56.1 vs.\ 58.7).

\section{Comparison with video--text alignment: details}
\label{sec:supp_align}
\paragraph{Mention rate.}
We assign narrated videos to the procedure of each benchmark by keywords (cholecystectomy 2{,}960 segments, gastric bypass 1{,}277, prostatectomy 2{,}605, gynaecology 3{,}526) and take, for each label, the share of these segments that contain one of its keywords; a metric has the median over its labels.
\paragraph{Never-named official metrics.}
With all labels, the difference alignment $-$ \method is, for SurgeNetXL-DINOv2 / SurgeNetXL-DINOv3 / OmniRAS, $-0.4$ / $-4.7$ / $-5.6$ points on SAR-RARP50 and $-2.5$ / $-3.0$ / $-1.1$ on GynSurg smoke F1.
\method keeps or raises them in 4 of the 6 cases (two metrics $\times$ three starts; SurgeNetXL-DINOv3: SAR-RARP50 $+2.7$, smoke $+2.3$; OmniRAS: SAR-RARP50 $+0.8$; SurgeNetXL-DINOv2: SAR-RARP50 unchanged) and loses less than alignment in the other two; its largest loss is on GynSurg smoke F1 from SurgeNetXL-DINOv2 ($-1.8$, alignment $-4.2$) (observed after the fact; the prediction of the main text concerns only the difference between the two).
With the read-out trained on 1, 2, 4 and 8 labelled videos, \method is above alignment in 6, 6, 6 and 5 of these 6 cases, and with all labels in 6 of 6 ($+3.8\pm2.6$, $+4.6\pm2.2$, $+2.9\pm1.0$, $+2.4\pm0.9$ and $+2.9\pm0.0$ points; deviation of the paired difference over the five repetitions; counted after the fact).
On the seven metrics whose labels the narration names, both are above the starting encoder at every budget (\method $+3.7$ to $+7.0$ points, alignment $+3.1$ to $+5.0$; \method above alignment in 71 of the 105 cases, seven metrics $\times$ three starts $\times$ five budgets).
\paragraph{Instrument properties.}
The three properties are taken from segmentation masks (annotated on SAR-RARP50, predicted on CholecT50); the captions mention image position in 0.20\% and zoom or distance in 0.06\% of the 41{,}766 segments.
The read-out is a ridge regression trained on the official training videos and scored by $R^2$ on the test videos.
Alignment is below its starting encoder in 15 of the 18 read-outs (three starts $\times$ two datasets $\times$ three properties; $-5.5$ points on average; \method $-2.1$).
With a $k$-nearest-neighbour read-out, \method is $3.1$ points above alignment (95\% interval over test videos $[0.9, 4.7]$; 12 of 18 cases).
The two further pairs of \method and alignment models come from the two SurgeNetXL starts (variants that withhold some concept names from both methods).
For the presence of the needle, thread and catheter on SAR-RARP50 and of the six instruments of CholecT50, the average precision of alignment relative to the starting encoder is $+1.4$ $[0.6, 2.3]$ and $+0.2$ $[-1.9, 1.9]$ points.

\paragraph{Cataract-LMM.}
The phase subset of Cataract-LMM~\cite{cataractlmm} has 150 videos from two hospitals (129 and 21) and 13 phases (12 surgical phases and idle).
The four folds are grouped by video and stratified by hospital, so that every video is tested once; the regularisation strength is chosen on a validation fold.
The encoder is frozen and the read-out is the linear classifier of the benchmarks (one clip of 8 frames every 4\,s); we report class-mean F1 per video, averaged over the 150 videos, and the mean over five read-out initialisations.
The 8 captions that show cataract surgery are about a pupil expansion ring; the words cataract, phaco-, capsulorhexis, viscoelastic, intraocular lens, capsule polishing and anterior chamber occur in none, and hydrodissection in 11 captions of other surgery.
In \cref{fig:named}a, its share is the median over the 12 surgical phases of the share of all captions that name the phase (0.00\%).
Phase F1 of the starting encoder / alignment / \method is 45.7 / 42.1 / 44.2 from SurgeNetXL-DINOv2, 33.7 / 34.6 / 35.5 from SurgeNetXL-DINOv3 and 64.1 / 63.1 / 64.6 from OmniRAS; \method $-$ alignment is $+2.1$ $[0.8, 3.6]$, $+0.9$ $[-0.6, 2.3]$ and $+1.5$ $[0.3, 2.8]$ (95\% paired bootstrap over videos), and $+2.0$, $+0.2$ and $+1.6$ in accuracy.
The untrained ViT-L reaches 21.5 and the best of the nine reference encoders 59.5 (V-JEPA~2); these are the two ends of the normalised scale of \cref{fig:named}a for this metric.
We fixed the criterion (\method above alignment on phase F1 from all three starts) before extracting the features.
With few labels, the read-out of each fold is trained on $k = 1, 2, 4, 8$ videos drawn from its two training folds (5 draws, the same videos for all versions) and the regularisation strength is chosen on the validation fold; averaged over $k$, \method $-$ alignment is $+1.2\pm0.4$, $+0.2\pm0.4$ and $+5.4\pm0.7$ points of phase F1 from the three starts (std over the draws), and the mean over the three starts is positive at every $k$ ($+1.6$, $+2.1$, $+2.6$ and $+2.8$), as we predicted before the read-out.
For the instruments, we use the 6{,}094 frames with instrument masks and the ridge read-out of \cref{fig:toolwhere} (area, horizontal and vertical position); alignment is 7.7 points below its starting encoder and \method 4.9.

\end{document}